\ifdefined\XeTeXversion\else
\ifdefined\pdfoutput
\pdfoutput=1
\fi
\fi

\documentclass{article}

\usepackage[T1]{fontenc}
\usepackage{microtype}
\usepackage{graphicx}
\usepackage{subcaption}
\usepackage{booktabs}
\usepackage{enumitem}
\usepackage{array}
\usepackage[hyperfootnotes=false]{hyperref}

\usepackage[preprint]{icml2027}
\hypersetup{pdfsubject={},pdfauthor={Anqi Li, Zhixuan Ge, Jiarong Qian, Wei Qiu}}

\usepackage{amsmath}
\usepackage{amssymb}
\usepackage{mathtools}
\usepackage{amsthm}
\usepackage[capitalize,noabbrev]{cleveref}

\icmltitlerunning{Looped Transformers Share One Feature Space and Repair Removed Features}

\begin{document}

\twocolumn[
\icmltitle{Looped Transformers Share One Feature Space\texorpdfstring{\\}{ }and Repair Removed Features}

\icmlsetsymbol{equal}{*}

\begin{icmlauthorlist}
\icmlauthor{Anqi Li}{aff1,equal}
\icmlauthor{Zhixuan Ge}{aff1,equal}
\icmlauthor{Jiarong Qian}{aff1}
\icmlauthor{Wei Qiu}{aff1}
\end{icmlauthorlist}

\icmlaffiliation{aff1}{Department of Electrical and Computer Engineering, Rice University, Houston, TX, USA}
\icmlcorrespondingauthor{Anqi Li}{al318@rice.edu}
\icmlcorrespondingauthor{Zhixuan Ge}{zg33@rice.edu}
\icmlcorrespondingauthor{Jiarong Qian}{jq20@rice.edu}
\icmlcorrespondingauthor{Wei Qiu}{wq8@rice.edu}

\icmlkeywords{sparse autoencoders, looped transformers, interpretability, protein language models}

\vskip 0.3in
]

\printAffiliationsAndNotice{\icmlEqualContribution}

\begin{abstract}
If we remove a feature from a looped transformer, does the next pass put it back?
We train sparse autoencoders (SAEs) on what each pass adds to the hidden state of two pretrained models, Ouro-1.4B for text and recAMPLIFY-1m for proteins.
In both, all four passes reuse features from one dictionary.
When we remove a concept's features on the first pass, the MLPs help write them back on the second.
Along the removal direction, only 23\% of the initial perturbation remains in Ouro and 14\% in recAMPLIFY, compared with 83\% and 98\% in their non-looped counterparts.
When we recompute and remove the features on every pass, the increase in prediction loss is 3.4 times the sum of the four single-pass increases in Ouro and 4.2 times in recAMPLIFY.
If we subtract the feature vectors measured on the unperturbed run at each pass, the ratios fall to 0.97 in Ouro and 2.08 in recAMPLIFY.
In recurrent versions of TinyLlama and OLMo-2, an adapter mixes the state with the input embedding and passes on just 3--7\% of the perturbation along its original direction. Repeated removals have nearly additive effects.
On Swiss-Prot, detectors built from a few recAMPLIFY features anticipate 1{,}138 annotations added since 2020.
\end{abstract}

\begin{figure*}[t]
\centering
\includegraphics[width=17cm]{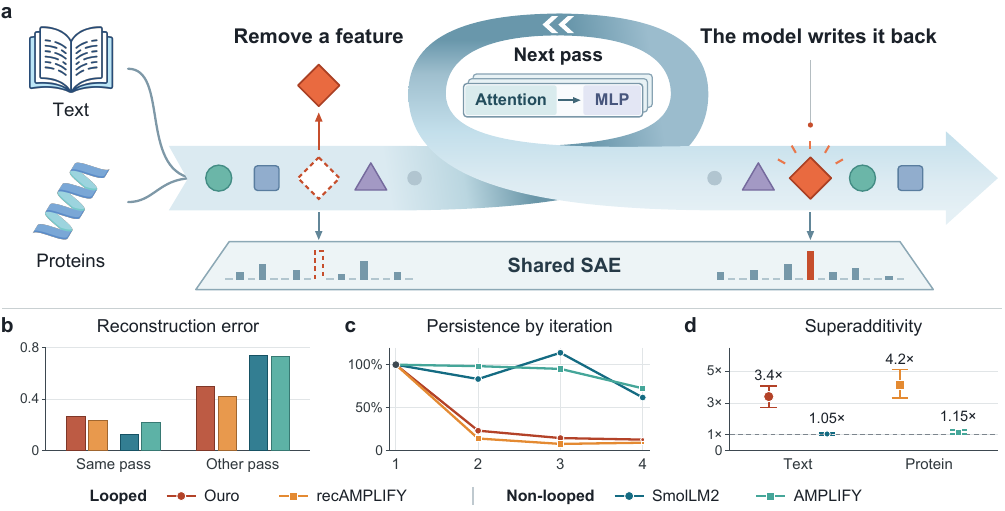}
\caption{\textbf{Looped transformers reuse features and write them back after removal.}
(a)~Ouro and recAMPLIFY each run the same stack of transformer layers four times. One SAE per model reads all four updates. When we remove a concept's features (orange diamond), the MLPs help write them back on the next pass. The bars illustrate the SAE activations.
(b)~Fraction of variance unexplained by an SAE trained on the same or another iteration.
(c)~After a single ablation at iteration 1, we track the fraction of the perturbation remaining along its original direction through iteration 4. Values above 100\% indicate amplification.
(d)~Loss increase from ablating all four iterations divided by the sum of the four single-iteration increases (95\% bootstrap intervals). Non-looped models use four layer groups.}
\label{fig:teaser}
\end{figure*}

\section{Introduction}
\label{sec:intro}

A looped transformer runs one block of layers, called the core, several times, so it computes more without adding parameters \citep{dehghani2019universal,lan2020albert,saunshi2025reasoning}.
Huginn and Ouro are looped language models pretrained on up to trillions of tokens \citep{geiping2025huginn,zhu2025ouro}, and recAMPLIFY brings the design to proteins \citep{jha2026recamplify}.
Applying the output layer to each iteration's hidden state shows how the model's prediction changes from one pass to the next \citep{lu2025latentcot,olszowiec2026monitoring}. We want to know which concepts each pass adds to that state.
In non-looped transformers, sparse autoencoders (SAEs) answer such questions by rewriting each activation as a sum of a few directions from a large learned dictionary \citep{bricken2023monosemanticity,cunningham2023sparse,gao2025scaling}.
Each direction is called a feature and often stands for one recognizable concept.
On protein language models, SAE features match domains, binding sites, and motifs closely enough to point at annotations that databases miss \citep{simon2025interplm,adams2025mechanistic,gujral2025sparse,silberg2025functional}.

Looping raises two questions about standard SAE practice.
First, each layer gets its own dictionary, or a crosscoder (an SAE with separate weights per layer) reads several layers at once \citep{lindsey2024crosscoders}.
The iterations of a looped model share weights, yet the same block can compute different things at different iterations \citep{wu2026shared,sesodia2026inside}.
Second, researchers test a feature by removing it from the hidden state at one layer and measuring how the output changes.
In a looped model, the same block runs again and can restore what we removed \citep{wang2026jacobian}.
Do the iterations need separate dictionaries? And what can a single removal tell us if the feature returns on the next pass?

We answer both questions in two looped models, the text model Ouro-1.4B \citep{zhu2025ouro} and the protein language model recAMPLIFY-1m \citep{jha2026recamplify}, which both iterate their core four times (\cref{fig:teaser}a).
For comparison, we split two non-looped transformers into four consecutive layer groups that stand in for iterations.
SmolLM2-1.7B matches Ouro's width and tokenizer \citep{benallal2025smollm2,zhu2025ouro}, and AMPLIFY-350M \citep{fournier2024amplify} was retrained with the same code and data as recAMPLIFY \citep{jha2026recamplify}.
We train SAEs on what each iteration adds to the hidden state.
We then remove the features that mark specific concepts, such as parts of speech and named entities in text or domains in proteins.

First, one dictionary works well across all four iterations in both looped models (\cref{fig:teaser}b).
In Ouro, an SAE trained on one iteration leaves 0.26 of that iteration's variance unexplained, versus 0.50 on the other three.
In recAMPLIFY, these shares are 0.24 and 0.42.
In the non-looped transformers, the unexplained share rises far more, from 0.12 to 0.74 in SmolLM2 and from 0.22 to 0.73 in AMPLIFY.
We also replace what each iteration adds with its SAE reconstruction and check how well the model still predicts.
In the looped models, one SAE for all iterations performs nearly as well as a separate SAE for each, whereas in the non-looped transformers it performs noticeably worse \mbox{(\cref{tab:shared})}.

Second, when we remove a concept's features at the first iteration, the second restores most of the missing component along the direction we removed.
Only 23\% is still missing in Ouro and 14\% in recAMPLIFY, compared to 83\% in SmolLM2 and 98\% in AMPLIFY (\cref{tab:ablation}, \cref{fig:teaser}c).
We call this \emph{loop repair}, a form of self-repair in which the same block gets another chance to write what was removed \citep{mcgrath2023hydra,rushing2024selfrepair}.
MLPs account for much of this repair. In recAMPLIFY, fixing MLP outputs at their unperturbed values leaves 85\% of the component missing. Fixing attention outputs leaves 32\% (\cref{fig:freeze}).

\begingroup\clubpenalty=10000
A single ablation lets the feature return. Recomputing its activation on each pass lets us remove it again.
With this repeated intervention, the increase in loss is 3.4 times the sum of the four single increases in Ouro and 4.2 times in recAMPLIFY.
The corresponding ratios are 1.05 in SmolLM2 and 1.15 in AMPLIFY (\cref{fig:teaser}d).
In both looped models, the hidden state keeps changing from one iteration to the next even as the loop repairs a removal (\cref{fig:extra}).\par\endgroup

\noindent\textbf{Contributions.}
\begin{itemize}[leftmargin=*,topsep=2pt,itemsep=1pt,parsep=0pt]
\item We show that a single SAE can reconstruct updates across iterations and track which features recur in both text and protein models (\cref{sec:shared}).
\item In Ouro and recAMPLIFY, MLPs help write removed features back. In recurrent TinyLlama and OLMo-2, the adapter mixes the hidden state with the input, attenuating the perturbation before the core runs again (\cref{sec:loop}).
\item Detectors built from a few recAMPLIFY features anticipate 1{,}138 Swiss-Prot annotations added since 2020. The detectors predict 911 annotations that homology transfer misses. Homology transfer predicts 60 that the detectors miss (\cref{sec:application}).
\end{itemize}

\section{Related Work}
\label{sec:related}

\paragraph{Looped transformers and their analysis.}
The Universal Transformer and ALBERT reuse layers \citep{dehghani2019universal,lan2020albert}.
Such looped models can imitate deeper networks and step-by-step algorithms \citep{saunshi2025reasoning}.
Recent looped language models feed the input in again at every iteration \citep{geiping2025huginn} or learn when to stop iterating \citep{zhu2025ouro}.
Other variants loosen weight sharing or let each token choose how many iterations to run \citep{bae2025relaxed,bae2025mor}.
Beyond text, recAMPLIFY brings this design to protein language models \citep{jha2026recamplify}.
Earlier work decodes predictions at each iteration \citep{lu2025latentcot,olszowiec2026monitoring}.
Other studies identify stages of computation \citep{blayney2026mechanistic}, transplant attention queries between iterations to study two-hop retrieval \citep{mu2026handoff}, or edit hidden states along directions from a Jacobian lens \citep{wang2026jacobian}.
SAEs have been trained on recurrent state updates \citep{young2026writesae} and on a recurrent puzzle solver \citep{rodrigues2026hrm}.

\paragraph{One dictionary across layers.}
In non-looped transformers, many middle layers use similar representations. Repeating, swapping or skipping some of them has little effect on performance \citep{sun2025painters,lad2024robustness}.
A multi-layer SAE learns one dictionary from activations across layers \citep{lawson2025mlsae}. Crosscoders jointly encode and reconstruct several layers \citep{lindsey2024crosscoders}. Transcoders approximate an MLP with a sparse set of features \citep{dunefsky2024transcoders}.
Matching features across separate dictionaries tracks how they change with depth \citep{balcells2024evolution}. In SDXL, SharedSAE uses one dictionary for four U-Net attention blocks and all 50 denoising steps \citep{lei2026sharedsae}.
We compare sharing across iterations with sharing across layer groups.
A concept can split across several SAE features, and more specific features can absorb a broader one \citep{chanin2025absorption}. Sparse probes on SAE features often score below dense linear probes \citep{kantamneni2025sparse}.

\paragraph{Self-repair and ablation.}
Later layers can compensate for an ablation \citep{mcgrath2023hydra,rushing2024selfrepair}, masking a component's role \citep{heimersheim2024patching}.
\citet{cui2026unreliable} optimize a residual perturbation to restore behavior while the targeted SAE features stay clamped.
On Sudoku, clearing the low-level state of the Hierarchical Reasoning Model \citep{wang2025hrm} at every step hurts accuracy much more than clearing it once \citep{rodrigues2026hrm}.
Ouro often overwrites early edits. An edit succeeds more often when applied in iterations 2--4 than in iteration 2 alone \citep{wang2026jacobian}.
We track which SAE features return and test how the next removal changes.

\paragraph{Stability of looped models.}
Deep equilibrium models directly compute the state that a shared block leaves unchanged \citep{bai2019deq}.
Looped models can converge or drift \citep{blayney2026mechanistic,logan2026pertoken}. Other work studies how hidden-state scale \citep{sharma2026readout} and agreement between training and inference \citep{viakhirev2026agreement} affect stability. Other approaches change the feedback path \citep{li2026rectified} or constrain the spectrum \citep{prairie2026parcae,yang2026stars}.
Huginn's states may come to rest, circle, or keep drifting \citep{geiping2025huginn}, while recAMPLIFY's updates can stay bounded even as its state keeps moving \citep{jha2026recamplify}.
We measure how much of a perturbation persists at and beyond the trained depth.

\paragraph{SAEs on protein language models and annotation.}
SAEs trained on ESM-2 find features for domains, motifs, and binding sites \citep{simon2025interplm,adams2025mechanistic,gujral2025sparse}.
These features have pointed to missing annotations, first in case studies \citep{simon2025interplm} and then in a systematic search for missing CATH structure labels \citep{silberg2025functional}.
\citet{makus2026biological} point out that validation can be circular when training sequences and annotations come from the same databases.
We therefore test candidates against related proteins, InterPro signatures, and a later Swiss-Prot release.

\section{Methods}
\label{sec:setup}

\subsection{Models and Updates}
\label{sec:models}

\paragraph{Looped models.}
Each token or amino-acid residue has a hidden state. A looped transformer applies the same block of layers, its core $C$, to the sequence of states on each iteration.
We train SAEs on the \emph{update} $U_k$, the difference between the core's output and input at iteration $k$.
Ouro-1.4B is a text model that runs all 24 of its layers (width 2048) four times in a loop and adds nothing between iterations \citep{zhu2025ouro}.
It is trained with a loss after every iteration, weighted by a learned exit probability.
Each iteration ends with an RMSNorm $N$, which rescales each state to a fixed size, so $h_k = N(C(h_{k-1}))$ and $U_k = C(h_{k-1}) - h_{k-1}$.
recAMPLIFY-1m is a protein language model trained for one million steps to predict masked residues \citep{jha2026recamplify}.
A two-layer prelude $P$ embeds the sequence into states of width $d=960$, and a ten-layer core $C$ runs $T=4$ times.
Unlike Ouro, recAMPLIFY feeds its input in again at every iteration.
Before each iteration, the prelude output and a fixed random vector $z_{\mathrm{init}}$ are added to the state, so with $e = P(x) + z_{\mathrm{init}}$,
\begin{equation}
  z_0 = z_{\mathrm{init}}, \quad z_k = C(z_{k-1} + e), \quad k = 1,\dots,T,
  \label{eq:rec}
\end{equation}
and the update is $U_k = z_k - (z_{k-1} + e)$.
After the last iteration, a read-out pass and a two-layer coda predict the masked residues, and only this final prediction enters the training loss (\cref{app:details}).
We repeat the text analyses on Ouro-2.6B, which loops 48 layers four times (\cref{app:ouro26}), and on Recurrent-TinyLlama, which loops eight layers of TinyLlama-1.1B four times \citep{mcleish2025teaching}.

\paragraph{Non-looped models.}
In each non-looped transformer, four consecutive layer groups stand in for the iterations, and what group $k$ adds to the hidden state acts as the update $U_k$.
SmolLM2-1.7B shares Ouro's tokenizer and width of 2048 \citep{benallal2025smollm2,zhu2025ouro}. We group its 24 layers into four sets of six.
AMPLIFY-350M \citep{fournier2024amplify} has 32 layers of the same width as recAMPLIFY, and the recAMPLIFY authors retrained it with the same code, data, and number of steps \citep{jha2026recamplify}.
Following recAMPLIFY, its first two layers act as the prelude, its last two as the coda, and the remaining layers form the four layer groups.
TinyLlama-1.1B \citep{zhang2024tinyllama} shares its tokenizer and starting weights with Recurrent-TinyLlama, so this third pair is the closest text match to the protein pair (\cref{app:tinyllama}).
Five more non-looped text models (Qwen2.5-1.5B, Qwen3-1.7B-Base, OLMo-2-1B, StableLM-2-1.6B, and Phi-1.5, \citealt{qwen2025qwen25,yang2025qwen3,olmo2024olmo2,bellagente2024stablelm2,li2023phi15}) serve as controls for random perturbations (\cref{app:controls}).

\paragraph{Data.}
Text models see 16{,}000 SAE-training and 1{,}000 held-out FineWeb-Edu documents \citep{penedo2024fineweb}.
Protein models see Swiss-Prot sequences of 30 to 510 standard amino acids \citep{uniprot2025}, with 50{,}000 SAE-training proteins (13.2M residues, half of them sampled) and 10{,}000 evaluation proteins (2.66M residues).

\subsection{Shared and Per-Iteration SAEs}
\label{sec:saes}

An SAE rewrites each update as a sparse sum of learned directions, called its features, which together form its dictionary.
Before training, we standardize each iteration's update with its own mean $\mu_k$ and scalar scale $s_k$ as $\tilde U_k = (U_k - \mu_k)/s_k$, so iterations with larger updates do not dominate the dictionary.
A TopK SAE \citep{gao2025scaling} with $m = 32{,}768$ features keeps only the $K=64$ most active features at each position,
\begin{equation}
  f = \mathrm{TopK}(W_{\mathrm{enc}}\tilde U_k + b_{\mathrm{enc}}), \quad \hat U_k = W_{\mathrm{dec}} f + b_{\mathrm{dec}},
  \label{eq:sae}
\end{equation}
and is trained to minimize $\lVert \tilde U_k - \hat U_k\rVert^2$.
A \emph{shared} SAE is trained on the updates of all iterations together.
A \emph{per-iteration} SAE is trained on one iteration only and has the same $m$, so the four together have four times the capacity.
To test whether iterations use the same directions, we apply each per-iteration SAE to the other iterations.
We compare the fraction of variance it leaves unexplained there, the cross-iteration FVU, with its FVU on its own iteration.
To test how reconstruction affects prediction, we replace all four updates with their SAE reconstructions.
We then report the loss recovered, $\mathrm{LR} = (\mathrm{CE}_{\mathrm{mean}} - \mathrm{CE}_{\mathrm{SAE}})/(\mathrm{CE}_{\mathrm{mean}} - \mathrm{CE}_{\mathrm{orig}})$, where $\mathrm{CE}$ is the prediction loss (cross-entropy) with the original updates, their reconstructions, or each update replaced by its mean.
LR is 1 when the model predicts as well as before and 0 when it predicts no better than with mean updates.

\subsection{Concepts and Probes}
\label{sec:concepts}

\paragraph{Text concepts.}
In 6{,}000 further FineWeb-Edu documents, spaCy \citep{honnibal2020spacy} tags every word with its part of speech and named-entity type.
In 844 windows of Python standard-library code, Python's own tokenizer labels keywords, built-in names, other names, strings, numbers, comments, and operators.
A token carries a concept when it overlaps a labeled word.
We randomly split the documents in half for feature selection and testing. Within each domain, we compare tokens that carry the concept with those that do not (\cref{app:textconcepts}).

\paragraph{Protein concepts.}
Protein concepts are 158 residue-level UniProt annotations found in at least 20 evaluation proteins, such as specific domains (ABC transporter), repeats, motifs, binding and active sites, modifications, targeting peptides, and secondary structure.
To keep similar proteins (homologs) apart, MMseqs2 \citep{steinegger2017mmseqs2} groups them into clusters.
We split whole clusters 20 times at random into two halves, select features on one half, and report F1 on the other (\cref{app:details}).

\paragraph{Probes.}
As in InterPLM \citep{simon2025interplm}, we threshold each feature's activation. We compute single-feature F1 over individual residues.
Dense probes, logistic regressions on all dimensions of the update $U_k$ or the state $z_k$, detect each concept.
For sparse probes \citep{gurnee2023finding,kantamneni2025sparse}, we select the $n$ SAE features with the largest standardized mean difference (SMD) between concept and other positions.

\subsection{Ablations and Persistence}
\label{sec:interventions}

\paragraph{Ablation.}
An ablation removes a set $\mathcal S$ of SAE features from the updates and records how much the prediction loss rises, $\Delta\mathrm{CE}$.
We subtract from $U_k$ what these features contribute to it, $\delta_k = s_k \sum_{j\in\mathcal S} f_j W_{\mathrm{dec},j}$, and leave the rest of the update unchanged.
A \emph{single-iteration ablation} removes $\delta_k$ at one iteration, and an \emph{all-iteration ablation} removes it at all four iterations.
An all-iteration ablation computes the feature activations at each iteration from the ablated run's update, so it also removes what the loop writes back.
The \emph{superadditivity ratio} divides the $\Delta\mathrm{CE}$ of the all-iteration ablation by the sum of the four single-iteration ones, so it is 1 when the effects add up.
The looped models use their shared SAE, and the non-looped ones use their per-group SAEs.
For each concept and iteration, we remove the eight features with the largest SMD on the selection half.
In the protein models, we do so for the 66 concepts that a dense probe on the update detects with F1 $\geq 0.3$, using up to 30 test-half proteins per concept.
We randomly split the residues into seven groups, mask one group at a time, and record loss at masked concept residues.
In the text models, we do so for the 36 concepts that these eight features detect with F1 $\geq 0.3$, using 40 test-half documents per concept.
We record the loss of predicting the token after each concept token.
We use two controls. One replaces $\delta_k$ at each position with a random vector of the same length. The other removes eight frequency-matched random features (three draws).

\paragraph{Persistence.}
Let $p$ be the change that a perturbation at iteration $k$ makes to the outgoing state $z_k$, and $\Delta z_{k+1}$ the change in the next state ($h_k$ and $\Delta h_{k+1}$ in Ouro).
For a removal, $p = -\delta_k$, except that in Ouro we take $p$ after the RMSNorm.
Persistence measures how much of the change remains along its original direction. Summing over positions, we compute
\begin{equation}
  \pi_{k} = \frac{\langle \Delta z_{k+1}, p\rangle}{\lVert p \rVert^2}.
  \label{eq:persist}
\end{equation}
A value of 1 means that the original component survives intact. At 0 the two runs agree along $p$, though they can still differ in other directions (\cref{tab:fullnorm}).
Because each core layer adds an attention output and then an MLP output, $\pi_k - 1$ splits exactly into one term per sublayer, which shows where the perturbation shrinks.
Each term projects the change in one sublayer's output onto $p$ and divides by $\lVert p\rVert^2$, and Ouro has one more term for its final RMSNorm.
Other perturbations are added to the outgoing state, after RMSNorm in Ouro.

\section{Results}
\label{sec:results}

\subsection{Iterations Share One Feature Space}
\label{sec:shared}
\label{sec:onedict}

\begin{table}[t]
\caption{\textbf{One dictionary serves every iteration of a looped model.} FVU is the fraction of update variance left unexplained (lower is better). We test each SAE on its training iteration or layer group (own) and on the others (cross, mean $\pm$ s.d.\ over three seeds). LR measures loss recovered when we reconstruct all four updates with one shared SAE or four separate SAEs, each as large as the shared SAE. An LR of 1 means no loss in predictive performance.}
\label{tab:shared}
\centering
\small
\setlength{\tabcolsep}{4pt}
\resizebox{\columnwidth}{!}{%
\begin{tabular}{@{}llcccc@{}}
\toprule
Model & Looped & FVU own & FVU cross & LR shared & LR per-iter.\\
\midrule
Ouro-1.4B     & yes & 0.262 & $0.500 \pm 0.005$ & 0.810 & 0.782\\
SmolLM2-1.7B  & no  & 0.123 & $0.737 \pm 0.073$ & 0.854 & 0.898\\
\midrule
recAMPLIFY-1m & yes & 0.236 & $0.420 \pm 0.002$ & 0.714 & 0.727\\
AMPLIFY-350M  & no  & 0.219 & $0.732 \pm 0.001$ & 0.339 & 0.458\\
\bottomrule
\end{tabular}}
\end{table}

We ask two questions. Can an SAE trained on one iteration reconstruct the others? And when we train one SAE on all four, do the same features fire at different iterations?
In Ouro, an SAE leaves 0.26 of its own iteration's variance unexplained and 0.50 of another iteration's, a rise of only 0.24 (\cref{tab:shared}, \cref{fig:teaser}b).
The rise is 0.18 in recAMPLIFY, against 0.61 in SmolLM2 and 0.51 in AMPLIFY.
The difference persists when we match depth. At the same depths as recAMPLIFY's first two iterations, AMPLIFY has a cross-iteration FVU of 0.74, compared with 0.40 in recAMPLIFY (\cref{app:controls}).
We also project each iteration's raw updates onto its own top 128 directions. Using another iteration's top 128 instead captures 81\% as much squared norm in recAMPLIFY and 60\% in AMPLIFY (\cref{app:extra}).

One shared SAE recovers more loss than four separate SAEs in Ouro and trails them by just 0.013 in recAMPLIFY (\cref{tab:shared}).
At the same total dictionary size in recAMPLIFY, one SAE with 32{,}768 features recovers more loss than four with 8{,}192 each (0.714 vs.\ 0.684).
Sharing lowers loss recovered by 0.04 in SmolLM2 and 0.12 in AMPLIFY at the widths in \cref{tab:shared}.

The iterations also reuse individual features. We call a feature specific to one iteration if that iteration accounts for at least 90\% of its activation. Such features contribute only 3.6\% of total activation in Ouro and 0.9\% in recAMPLIFY, compared with 82.7\% in SmolLM2 and 29.6\% in AMPLIFY (\cref{tab:reuse}).

\begin{figure}[t]
\centering
\includegraphics{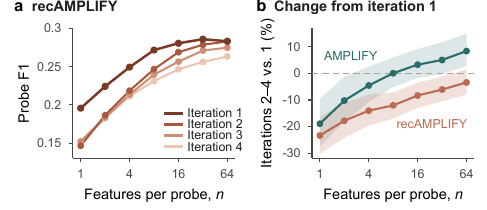}
\caption{\textbf{Later iterations spread a concept over more features, in looped and non-looped models alike.}
(a)~At each recAMPLIFY iteration, we use its own SAE and train sparse probes on the $n$ features with the largest SMD. We average test F1 over three seeds and the 155 concepts for which F1 is defined.
(b)~Relative change from iteration 1 to the mean over iterations 2--4 (layer groups in AMPLIFY). Zero means no change. Shading shows 95\% intervals over concepts.}
\label{fig:sparse}
\end{figure}

\paragraph{Later iterations spread concepts over more features.}
\phantomsection\label{sec:dispersion}
In recAMPLIFY, a dense probe on the hidden state detects protein concepts almost as well after iteration 4 as after iteration 1 (mean F1 0.30 against 0.33, and 0.14 from the prelude output).
Single SAE features, however, match concepts less well in later iterations.
One feature at iteration 1 marks the ABC transporter domain with F1 0.61.
At iteration 2, the best single feature reaches only 0.22, whereas sixteen together reach 0.82.
Across concepts, a one-feature sparse probe scores 23\% lower on iterations 2 to 4 than on iteration 1, but a 64-feature probe scores only 3\% lower (\cref{fig:sparse}b).
The later iterations thus spread the same information over more features.
The later layer groups of AMPLIFY spread concepts in the same way (\cref{fig:sparse}b), so the spreading comes with depth rather than with the loop.
A single feature's score shows how concentrated a concept is, not how much an iteration knows about it.
Our concept ablations therefore remove eight features per concept (\cref{sec:loop}).

\subsection{The Loop Repairs Removed Features}
\label{sec:loop}

\begin{table}[t]
\caption{\textbf{Removing concept features at every iteration raises loss more than the four single removals combined in Ouro and recAMPLIFY.} We remove eight features per concept and iteration for 36 text and 66 protein concepts. Brackets give 95\% bootstrap intervals over concepts. Persistence $\pi_k$ measures the component left along the removal direction after one more iteration (\cref{eq:persist}). We pool next-token loss over concept tokens in text and average masked-residue loss changes over concepts in proteins. For protein ratios, we set negative single-iteration changes to zero before summing. Other tokens or residues are those outside the concept. Orthogonal removals keep their length and are perpendicular to earlier removals at each position.}
\label{tab:ablation}
\centering
\small
\setlength{\tabcolsep}{3pt}
\resizebox{\columnwidth}{!}{%
\begin{tabular}{@{}lcc@{}}
\toprule
 & Looped & Non-looped\\
\midrule
\multicolumn{3}{@{}l}{\emph{Text: Ouro-1.4B and SmolLM2-1.7B}}\\
$\Delta$CE, one iteration (1/2/3/4) & .11/.002/.007/.32 & .19/.012/.052/.37\\
$\Delta$CE, all iterations & 1.51 [1.09, 1.97] & 0.66 [.45, .89]\\
\quad random features / other tokens & 0.012 / 0.22 & 0.009 / 0.034\\
$\pi_k$, concept features ($k=1/2/3$) & 0.23 / $-0.03$ / $-0.04$ & 0.83 / 0.55 / 0.98\\
$\pi_1$, random features / direction & 0.15 / 0.03 & 0.56 / 0.23\\
All iterations $\div$ sum of single & 3.4 [2.7, 4.1] & 1.05 [0.96, 1.13]\\
\quad orthogonal removals & 2.8 [2.2, 4.2] & 1.03 [0.97, 1.09]\\
\midrule
\multicolumn{3}{@{}l}{\emph{Protein: recAMPLIFY-1m and AMPLIFY-350M}}\\
$\Delta$CE, one iteration (1/2/3/4) & .0045/.0035/.0052/.0095 & .19/.16/.038/.060\\
$\Delta$CE, all iterations & 0.104 [.076, .136] & 0.518 [.34, .73]\\
\quad random features / other residues & 0.0004 / 0.034 & 0.0007 / 0.070\\
$\pi_k$, concept features ($k=1/2/3$) & 0.14 / 0.25 / 0.63 & 0.98 / 0.94 / 0.71\\
$\pi_1$, random features / direction & 0.22 / 0.19 & 0.70 / 0.87\\
All iterations $\div$ sum of single & 4.2 [3.3, 5.1] & 1.15 [1.05, 1.31]\\
\quad orthogonal removals & 1.75 [1.52, 1.97] & 1.11 [1.02, 1.26]\\
\bottomrule
\end{tabular}}
\end{table}

\paragraph{The next iteration writes removed features back.}
\phantomsection\label{sec:contraction}
After we remove a concept's eight features at iteration 1, we measure how much is still missing along the same direction after iteration 2.
The answer is 23\% in Ouro and 14\% in recAMPLIFY, compared with 83\% in SmolLM2 and 98\% in AMPLIFY (\cref{tab:ablation}, \cref{fig:teaser}c).
Persistence is lower in Ouro than in SmolLM2 for all 36 concepts. For removals at iteration 2, it falls to $-0.03$ in Ouro, compared with 0.55 in SmolLM2.

How much of this component comes back through the same eight features?
In recAMPLIFY, they account for 90\% of the restored component after a removal at iteration 1, and 97\% and 100\% after iterations 2 and 3 (\cref{tab:writeback}).
In Ouro, the corresponding shares are 25\%, 84\% and 86\%. Its first iteration also shares the fewest features with the others (\cref{tab:reuse}).
In SmolLM2 and AMPLIFY, the removed features barely return.

Can we read out the concept again?
After a first-pass removal in Ouro, the distance to the clean state grows on the next pass for 33 of 36 concepts. Yet the gap in readout F1 between the clean and ablated runs narrows for all 36.
We fit a separate linear probe to clean states at each iteration and use it for both runs. From the first to the second iteration, the mean F1 gap falls from 0.370 to 0.091 in Ouro and from 0.406 to 0.057 in recAMPLIFY (\cref{tab:fullnorm,tab:readout}).

Even random perturbations lose much of their original component (\cref{fig:controls}a, \cref{app:jacobian}).
The median token in Ouro retains 5\% after one more iteration. Six non-looped text models retain 17--41\% after the first layer group and 60--93\% after the third.
In recAMPLIFY, 22\% remains after we remove frequency-matched random features and 19\% for a random direction of the same size, against 70\% and 87\% in AMPLIFY.

\paragraph{Why does repeated removal cost more?}
\phantomsection\label{sec:superadd}
The superadditivity ratio of concept features is 3.4 in Ouro and 4.2 in recAMPLIFY, against 1.05 in SmolLM2 and 1.15 in AMPLIFY (\cref{fig:teaser}d).
Removing concept features at all four iterations raises loss 130 times as much as removing equally frequent random features in Ouro and 260 times as much in recAMPLIFY.

When a feature returns, the next ablation removes it again.
At each position and iteration, we record the selected features' contribution in a clean run. Recomputing the vectors during ablation increases the sum of their squared norms by a factor of 2.6 in Ouro and 2.0 in recAMPLIFY.
In one control, we rescale each recomputed vector to its recorded length. In the other, we subtract the recorded vector itself.
In Ouro, the superadditivity ratio falls from 3.41 to 1.30 with length matching and to 0.97 with replay.
In recAMPLIFY, the corresponding ratios are 4.15, 2.02 and 2.08. Even with replay, the joint loss increase is twice the sum of the four single-pass increases (\cref{tab:jointloss}).

In a separate test, we keep the length of each removal but make it orthogonal to all earlier removals at that token.
The superadditivity ratio is then still 2.8 in Ouro and 1.75 in recAMPLIFY, against 1.03 in SmolLM2 and 1.11 in AMPLIFY (\cref{tab:ablation}).

In the larger Ouro-2.6B, the ratio is 4.8 and the iterations again share one feature space (\cref{app:ouro26}).
Looped models built from TinyLlama and OLMo-2 also share one feature space and repair removed features, but by another route (\mbox{\cref{app:tinyllama}}).
Before each iteration, a linear layer mixes the state with the input embedding. Only 3--7\% of the removal reaches the core along its original direction.
Little therefore needs to be written back, and removals at every iteration nearly add up (superadditivity ratios 1.20 and 1.16).

\begin{figure}[t]
\centering
\includegraphics{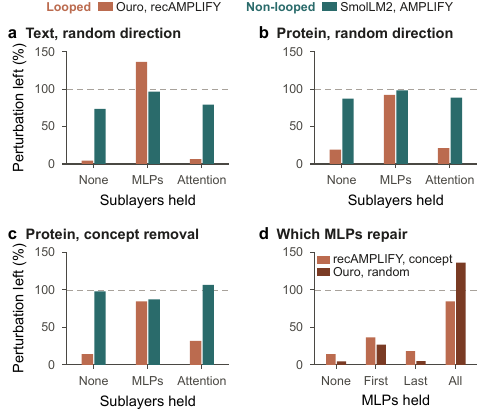}
\caption{\textbf{Fixing MLP outputs at their clean values disrupts repair much more than fixing attention outputs.} We perturb the state after iteration 1 and measure persistence after iteration 2 (\cref{eq:persist}, dashed line at 100\%). In the second iteration, all sublayers respond normally (none) or we replace selected outputs with those from the clean run. For non-looped models we use the first two layer groups.
(a)~We add a random vector a quarter the length of the update, after RMSNorm in Ouro, and pool over tokens.
(b,~c)~We remove eight concept features (c) or apply a random perturbation of the same length (b), pooling over residues of 66 concepts.
(d)~We fix no MLP outputs, the first or last set, or all of them. First and last refer to layers 1--2 and 9--10 in recAMPLIFY (concept removal) and 1--6 and 19--24 in Ouro (random direction).}
\label{fig:freeze}
\end{figure}

\paragraph{Holding the MLPs fixed disrupts repair.}
\phantomsection\label{sec:mechanism}
\label{sec:where}
We record sublayer outputs in a clean run. After perturbing the state, we replace selected outputs on the next pass with their recorded values (\cref{fig:freeze}).
In recAMPLIFY, 14\% of a first-pass concept removal remains after the second pass. Fixing MLP outputs raises this to 85\%, and fixing attention outputs raises it to 32\%. For a random perturbation of the same size, the corresponding values are 19\%, 92\% and 21\%.
In Ouro, 5\% of a random perturbation remains with all sublayers free to respond and 7\% with attention outputs fixed. With MLP outputs fixed, persistence reaches 74\% before the final RMSNorm and 137\% after it.

Does this repair affect prediction loss? When we recompute each removal in Ouro, the joint loss increase exceeds the sum of the four single-pass increases by 1.07. Fixing only the second pass's MLP outputs at their clean values reduces this excess by 0.34 (\cref{tab:jointloss}).

The first layers of the core account for much of the drop in persistence (\cref{fig:freeze}d, \cref{app:freeze}).
Holding the MLPs of the first fifth of the core leaves 37\% of a concept removal in recAMPLIFY, against 18\% for the last fifth.
In Ouro, holding the first or last quarter leaves 27\% or 5\% of a random direction.
The non-looped transformers keep far more: AMPLIFY keeps 98\% of a concept removal, or 88\% with its MLPs held.
SmolLM2 keeps 74\% of a random direction pooled over tokens, or 97\% with its MLPs held.

\begin{table}[t]
\caption{\textbf{MLPs oppose perturbations along their original direction.} Each entry sums the projections of one kind of sublayer's change onto the perturbation over the next iteration (\cref{sec:interventions}), and persistence is 1 plus both entries (random directions as in \cref{fig:freeze}a--b). Clean state: the unperturbed state minus its batch mean replaces the perturbation, showing how much of its normal input an iteration keeps (Ouro: iterations 2 to 4, before the final RMSNorm).}
\label{tab:sublayer}
\centering
\small
\setlength{\tabcolsep}{3pt}
\resizebox{\columnwidth}{!}{%
\begin{tabular}{@{}llccc@{}}
\toprule
Model & Perturbation & Attention & MLP & Persistence\\
\midrule
recAMPLIFY & concept features & $-0.24$ & $-0.62$ & 0.14\\
           & random direction & $-0.04$ & $-0.76$ & 0.19\\
           & clean state      & $+0.95$ & $-0.55$ & 1.41\\
\midrule
AMPLIFY-350M & concept features & $-0.12$ & $+0.11$ & 0.98\\
             & random direction & $-0.02$ & $-0.11$ & 0.87\\
             & clean state      & $+0.39$ & $+0.24$ & 1.62\\
\midrule
Ouro-1.4B & random direction & $-0.22$ & $-0.73$ & 0.05\\
          & clean state      & $-0.22$ to $-0.28$ & $-0.29$ to $-0.31$ & 0.43--0.46\\
\bottomrule
\end{tabular}}
\end{table}

\paragraph{The MLP terms account for the repair.}
Splitting persistence into one term per attention or MLP sublayer shows the same result without holding anything fixed (\cref{sec:interventions}, \cref{tab:sublayer}).
A negative term means that the sublayer opposes the perturbation along its original direction.
In both looped models, the MLP terms are by far the most negative, whereas in AMPLIFY's second layer group they sum to $+0.11$ for a concept removal and so enlarge it.
Ouro's final RMSNorm changes persistence by less than 0.01 when all sublayers can respond. In recAMPLIFY the iterations have no normalization between them.
Even in the clean run, the MLPs subtract a component along the input state.
In Ouro, the final RMSNorm rescales the state to a fixed size.
In recAMPLIFY, attention rebuilds it and recovers part of a removed concept from nearby residues (\cref{app:sublayer}).
We divide the persistence of a random perturbation by that of the clean state. This ratio is 0.13 in recAMPLIFY and 0.07--0.15 in Ouro, compared with 0.54 in AMPLIFY and at least 0.57 in SmolLM2.

\begin{figure}[t]
\centering
\includegraphics{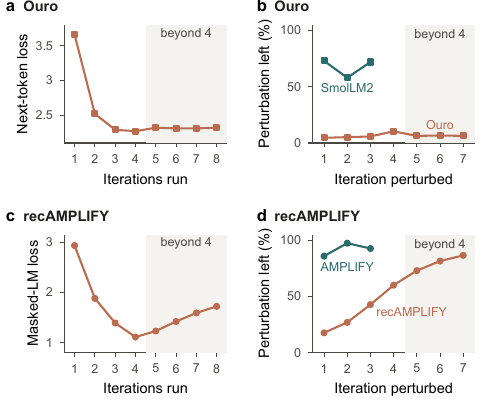}
\caption{\textbf{Beyond four iterations, loss and persistence rise in recAMPLIFY and stay low in Ouro.} Shading marks iterations beyond four, which recAMPLIFY never ran in training and Ouro ran only in its first pretraining stage.
(a,~c)~Loss as the looped models run up to eight iterations.
(b,~d)~Share of a random perturbation (a quarter of the update) left after the next iteration, pooled over tokens (teal: SmolLM2 and AMPLIFY).}
\label{fig:extra}
\end{figure}

\paragraph{The loop repairs a state that keeps moving.}
\phantomsection\label{sec:convergence}
An iteration can restore a missing component while the state itself keeps changing. To see how long this continues, we run both looped models for up to eight iterations (\cref{fig:extra}).
Both finish training with four iterations. Ouro ran eight during the first 3 trillion of its 7.7 trillion pretraining tokens \citep{zhu2025ouro}.
recAMPLIFY's masked-LM loss falls from 2.93 to 1.11 over the four trained iterations and rises again to 1.72 at eight, while its state keeps growing (\cref{app:extra}).
Its loop repair weakens iteration by iteration until 86\% of a random perturbation made after iteration 7 is still present one iteration later, close to AMPLIFY (\cref{fig:extra}d).
Ouro, which normalizes the state after every iteration, keeps its loss between 2.27 and 2.32 from iteration 4 to 8.
For random perturbations with 30\% of the state's norm, persistence stays between 5\% and 10\% even after iterations 5--7 (\cref{app:extra}).
Its state still moves, as \citet{blayney2026mechanistic} also found.
Both models repair perturbations within four iterations. When we extend the loop to eight, only Ouro maintains both a stable loss and low persistence (\cref{fig:extra}).

\subsection{Application: Missing Protein Annotations}
\label{sec:application}
Can recAMPLIFY features predict which annotations Swiss-Prot will add (\cref{sec:annotation})?
For each concept, a logistic regression on up to eight shared-SAE features marks individual residues.
Trained on January 2020 labels, the detectors flag 36{,}358 unannotated protein--concept pairs across 30 concepts.
By release 2026\_04, Swiss-Prot had added the annotation at a predicted residue for 1{,}138 pairs (3.1\%).
Homology transfer from the same 2020 data predicted 227 of these annotations and 60 others that the detectors missed.

\begingroup\widowpenalty=10000
One feature marks the lipobox cysteine where bacterial lipoproteins attach their membrane anchor, and its detector flags 181 bacterial proteins that carry the motif without the annotation.
The lipoprotein PROSITE profile marks 44\% of them, but only 0.5\% of the motif-carrying proteins that the detector skips.\par\endgroup

\section{Discussion and Limitations}
\label{sec:discussion}

A concept can become easy to read out again even when the hidden state moves farther from its unperturbed value. The shared SAE lets us follow the features we removed. After a first-pass removal, the original features account for a quarter of the restored component in Ouro and nine tenths in recAMPLIFY.

\paragraph{Implications.}
For the TopK SAEs we tested, one dictionary works well across iterations and makes their features easy to compare.
To remove a feature whenever it returns, we recompute its activation on each pass. To compare interventions at a fixed removal size, we use the lengths measured in the clean run.
To read out a concept, we use several features together, since later iterations spread the concept over more of them (\cref{sec:dispersion}).

\paragraph{Limitations.}
We study two looped models in depth. Only the protein pair shares data and training.
Our SAEs use TopK with $K=64$.
Our SAEs consistently recover less loss in AMPLIFY than in recAMPLIFY. Individual features and the best iteration for detecting a given concept vary across SAE seeds, so we base our conclusions on aggregate results.

\section*{Impact Statement}

This paper studies how looped transformers store information and repair changes to their hidden state.
It also uses the features of a looped protein language model to propose missing protein annotations.
A feature removed once can return on the next pass. Comparing single and repeated removals helps researchers distinguish the effects of these interventions.
The annotation candidates are computational predictions, and about nine in ten lack independent support.
None was tested in the lab, so they are hypotheses for curators, and adding them to databases without review could spread errors.
We use public models and public data (Swiss-Prot, FineWeb-Edu) and do not foresee risks beyond those of the underlying language models.

\section*{AI Use Statement}

We used large language model assistants to help write and debug analysis code, run and summarize experiments, search the literature, make figures, and edit the paper.
The authors directed the research, verified all code, results and citations, and take full responsibility for the content of the paper.

\newpage
\appendix
\onecolumn
\section{Measures}
\label{app:metrics}

\Cref{tab:metrics} defines the seven measures used in the main text. We list the remaining measures in \cref{tab:metrics2}.

\begin{table}[ht]
\caption{\textbf{Seven measures used in the main text.}}
\label{tab:metrics}
\centering
\small
\begin{tabular}{@{}>{\raggedright\arraybackslash}p{0.2\textwidth}>{\raggedright\arraybackslash}p{0.6\textwidth}>{\raggedright\arraybackslash}p{0.14\textwidth}@{}}
\toprule
Measure & What it shows & Where\\
\midrule
Cross-iteration FVU & Variance of one iteration's update that the SAE of another iteration fails to reconstruct (0 perfect, 1 mean) & \cref{sec:onedict}\\
Loss recovered (LR) & Prediction quality kept when SAE reconstructions replace all updates (1 all kept) & \cref{sec:onedict}\\
Sparse-probe F1 & How well the $n$ features with the largest SMD at one iteration detect a concept & \cref{sec:dispersion}\\
$\Delta$CE & Increase in next-token loss after concept tokens or in masked-residue loss at concept positions & \cref{sec:superadd}\\
Persistence $\pi_k$ & Signed fraction of a perturbation remaining along its original direction one iteration later (1 unchanged, 0 no component along that direction) & \cref{sec:contraction}\\
Superadditivity ratio & $\Delta$CE of the all-iteration ablation over the sum of single-iteration ones (1 additive) & \cref{sec:superadd}\\
Confirmation rate & Share of candidates that a later Swiss-Prot release annotates at the fired residues & \cref{sec:annotation}\\
\bottomrule
\end{tabular}
\end{table}

\begin{table}[ht]
\caption{\textbf{Secondary measures}, used in the appendix or as supporting detail.}
\label{tab:metrics2}
\centering
\small
\begin{tabular}{@{}>{\raggedright\arraybackslash}p{0.2\textwidth}>{\raggedright\arraybackslash}p{0.6\textwidth}>{\raggedright\arraybackslash}p{0.14\textwidth}@{}}
\toprule
Measure & Definition & Where\\
\midrule
Single-feature F1 & Per-residue F1 of one feature switched on above a fraction $t$ of its maximum activation & \cref{tab:dispersion}\\
Update-probe F1 & F1 of a logistic-regression probe on the raw update $U_k$ & \cref{tab:dispersion}\\
Sublayer terms & $\langle \Delta a_\ell, p\rangle/\lVert p\rVert^2$ and $\langle \Delta m_\ell, p\rangle/\lVert p\rVert^2$, the parts of $\pi_k - 1$ due to the attention and MLP sublayers of core layer $\ell$, whose outputs change by $\Delta a_\ell$ and $\Delta m_\ell$ & \cref{sec:where}, \cref{tab:sublayer}\\
Clean-state persistence & Persistence (\cref{eq:persist}) of the unperturbed state minus its batch mean, i.e., how much of its normal input an iteration keeps & \cref{tab:sublayer}\\
Retention ratio & Persistence of a perturbation divided by clean-state persistence. Values below 1 indicate that the clean state persists more strongly along its own direction & \cref{app:sublayer}\\
Random direction & A random direction added to the outgoing state at every position. Its size matches the removal it replaces (\cref{tab:ablation}, \cref{fig:freeze}b--c), a quarter of the update (\cref{fig:freeze}a, \cref{fig:extra}) or a fixed share of the state (\cref{fig:controls}b, \cref{sec:convergence}), and persistence is compared only at equal size & \cref{app:jacobian}\\
Norm ratio & $\lVert \Delta z_{k+1}\rVert/\lVert p\rVert$, the change of the next state in all directions relative to the perturbation & \cref{app:controls}\\
Cosine and subspace overlap & Alignment of the vectors removed at adjacent iterations, and overlap of the subspaces spanned by the decoder vectors of the selected features & \cref{fig:geometry}\\
Eigenvalues below 0.5 & Fraction of eigenvalues below 0.5 for the symmetric part of the Jacobian of one iteration & \cref{tab:jacobian}\\
Support rate & Share of candidates with a homolog annotated at the aligned residue or with the concept's InterPro signature & \cref{tab:scan}, \cref{tab:baselines}\\
\bottomrule
\end{tabular}
\end{table}

\section{Implementation Details}
\label{app:details}

\paragraph{Models.}
recAMPLIFY-1m loads from the \texttt{chandar-lab/recamplify} repository (revision \texttt{8cd7242}) with transformers 4.57.6, because later versions zero the rotary buffers and give NaN outputs.
AMPLIFY-350M (32 layers, width 960) is the checkpoint that the recAMPLIFY authors retrained for one million steps with the same code and data as recAMPLIFY \citep{jha2026recamplify}, not the original AMPLIFY release.
We split it into a prelude (first two layers), four consecutive groups and a coda (last two layers).
Ouro-1.4B and SmolLM2-1.7B both have 24 layers of width 2048, and SmolLM2 has four groups of six layers each.
Hooks on the first and last core layer of recAMPLIFY record $U_k$, and the recorded inputs match $z_{k-1}+e$ to a relative error of $5\times10^{-8}$.
For Ouro, the recorded iteration inputs match the normalized previous outputs exactly.
Before the coda, the released recAMPLIFY code runs the core once more on $z_T + z_{\mathrm{init}}$, a read-out pass that all our losses include but our SAEs do not split.

\paragraph{SAEs.}
We train TopK SAEs with $K=64$ and $m=32{,}768$ features using Adam ($\beta_1=0.9$, $\beta_2=0.999$) at a learning rate of $2\times10^{-4}$ on batches of 4{,}096 updates.
The learning rate rises linearly over the first 1{,}000 steps and falls linearly to zero over the last 20\% of steps, with gradients clipped to norm 1.
The loss is the squared reconstruction error divided by the batch variance.
We use the AuxK loss of \citet{gao2025scaling} with weight 1/32. Among features inactive for 5M training vectors, the 512 with the largest pre-activations help reconstruct the remaining error.
Decoder vectors $W_{\mathrm{dec},j}$ are rescaled to unit norm after every step, and the encoder starts as the transpose of a random decoder.
The scale $s_k$ of \cref{sec:saes} is the root-mean-square entry of the centered update of iteration $k$.
The protein SAEs use half of the residues from 50{,}000 training proteins.
The text SAEs use about 4.1M FineWeb-Edu tokens (first 512 tokens of 16{,}000 documents, with the first four positions dropped and half of the rest kept).
Every SAE sees about 129M training vectors for proteins (31{,}590 steps) and 127M for text (about 31{,}100 steps).
A shared SAE therefore passes 5 times over the protein updates and 8 times over the text updates, while a per-iteration SAE passes 20 and 32 times.
We measure loss recovered on 1{,}000 held-out proteins with 15\% of residues masked, or on 1{,}000 held-out documents.
Replacing all four updates with the shared SAE's reconstructions raises recAMPLIFY's masked-LM loss on these proteins from 1.14 to 1.65, and replacing them with their means raises it to 2.92.
On the larger sample of \cref{fig:extra}, the clean loss is 1.11.
Later updates are harder to compress: with a separate 32k dictionary each, FVU rises from 0.15 at iteration 1 to 0.31 at iteration 4.

\paragraph{Concept splits.}
MMseqs2 clusters the 10{,}000 evaluation proteins at 30\% identity and 80\% coverage into 5{,}045 clusters (largest 46 proteins).
We assign whole clusters of proteins to ten subsets.
Twenty times, a random half of the subsets picks features and thresholds, and we report F1 on the other half.
A concept is scored only when it appears on both sides.
A feature is on at a residue when its activation is above a fraction $t \in \{0, 0.15, 0.3, 0.5, 0.7\}$ of its maximum, with the threshold picked on the selection half.
The SMD of a feature is the number of standard deviations between its mean activation on concept residues and on other residues.
Sparse probes fit a logistic regression on the top $n \in \{1,2,4,\dots,64\}$ features by SMD.

\paragraph{Detectors and baselines.}
For the baseline comparison, all three detector sets use subsets 0 to 4 of one cluster split for selection and subsets 5 to 9 for testing.
Within the selection half, five-fold cross-validation picks $n \in \{1,2,4,8\}$ inputs (SAE features or standardized update dimensions ranked by $|\mathrm{SMD}|$) or the L2 penalty of the dense probe (scikit-learn's inverse strength $C \in \{10^{-6},\dots,1\}$).
It also picks a threshold from pooled out-of-fold F1, after which the model is refit and tested.
Matched-$N$ comparisons take the top $N$ candidates of each set by detector score, with $N$ the smallest candidate count across sets, and bootstrap over concepts.
The time-split detectors repeat this setup with 2020\_01 labels only, so no later annotation enters their features, iteration or threshold.

\paragraph{Compute.}
All experiments ran on NVIDIA RTX PRO 6000 Blackwell GPUs with 96\,GB of memory.
Training one SAE takes about half an hour on one GPU, and never more than 1.5 hours.
Scanning all of Swiss-Prot with one set of detectors takes about one GPU hour.

\paragraph{Code.}
We will release our code, SAE weights and concept labels.

\section{SAE Seeds}
\label{app:seeds}

\begin{table}[ht]
\caption{\textbf{Summary statistics hold across three SAE seeds} (mean $\pm$ s.d.\ or values for seeds 0/1/2). Statistics use the per-iteration SAEs, except that ablations use the shared SAE for recAMPLIFY and Ouro and for the most active features of SmolLM2 (\cref{app:controls}).}
\label{tab:seeds}
\centering
\small
\setlength{\tabcolsep}{3pt}
\begin{tabular}{@{}lcc@{}}
\toprule
 & recAMPLIFY & AMPLIFY-350M\\
\midrule
Own-iteration FVU & $0.236 \pm 0.002$ & $0.219 \pm 0.001$\\
Cross-iteration FVU & $0.420 \pm 0.002$ & $0.732 \pm 0.001$\\
Loss recovered & $0.729 \pm 0.002$ & $0.456 \pm 0.002$\\
Single-feature F1, later vs.\ first & $-22/-23/-25\%$ & $-19/-12/-14\%$\\
Concepts best first / later & 23/11, 24/11, 20/13 & 14/26, 9/22, 14/31\\
$\Delta$CE, all iterations & $0.106 \pm 0.002$ & $0.494 \pm 0.026$\\
$\Delta$CE, random features & $0.0005 \pm 0.0002$ & $0.0009 \pm 0.0002$\\
All $\div$ sum of single & $4.18 \pm 0.09$ & $1.21 \pm 0.07$\\
$\pi_1$, concept features & $0.140 \pm 0.005$ & $0.967 \pm 0.018$\\
Attention / MLP term (mean) & $-0.24$ / $-0.62$ & $-0.14$ / $+0.10$\\
\midrule
 & Ouro-1.4B & SmolLM2-1.7B\\
\midrule
Own-iteration FVU & $0.262 \pm {<}0.001$ & $0.123 \pm {<}0.001$\\
Cross-iteration FVU & $0.500 \pm 0.005$ & $0.737 \pm 0.073$\\
All $\div$ sum of single, concept features & $3.44 \pm 0.11$ & $1.05 \pm 0.03$\\
\quad orthogonal removals & $2.51 \pm 0.22$ & $1.04 \pm 0.03$\\
$\pi_1$, concept features & $0.228 \pm 0.009$ & $0.821 \pm 0.012$\\
$\pi_2$, concept features & $-0.030 \pm 0.005$ & $0.532 \pm 0.025$\\
All $\div$ sum of single, most active features & $2.74 \pm 0.08$ & $0.79 \pm 0.02$\\
\bottomrule
\end{tabular}
\end{table}

Individual features reproduce less well than summary statistics.
Of the seed-0 features, only 1--3\% have a decoder vector with cosine $\geq 0.9$ in another seed's dictionary, and 5--14\% have one with cosine $\geq 0.7$.
Weighted by activation count, features with a $\geq 0.7$ match carry 25--35\% of recAMPLIFY's activations, and 35--63\% of concept-aligned features (test F1 $\geq 0.5$) have such a match.
The set of concepts judged best at iteration 1 overlaps across seeds with Jaccard 0.44 (shared SAE), 0.60 (per-iteration SAEs) and 0.34 (AMPLIFY).
Fourteen concepts are best at iteration 1 in all three per-iteration seeds, including transmembrane segments, signal peptides, the protein kinase, ATP-grasp, Homeobox, Peptidase S1 and RRM domains and ANK and WD repeats.
No concept is best at later iterations in all three seeds.

\section{Application to Proteins: SAE Features Flag Missing Annotations}
\label{sec:annotation}

If the features of the shared SAE capture biology, and not just the labels used to pick them, they should find annotations that Swiss-Prot still lacks.
We build concept detectors from the shared SAE and test them first against independent evidence and then on a later Swiss-Prot release.
Because later iterations spread a concept over more features (\cref{sec:dispersion}), each detector uses up to eight of them.

\paragraph{Detectors.}
For each concept, we rank SAE features by absolute SMD on the selection half. Using five-fold cross-validation on that half, we choose the iteration, the number of features (1, 2, 4 or 8) and the decision threshold.
We refit the logistic regression on the full selection half and evaluate it on the held-out half.
We retain 51 detectors with test F1 $\geq 0.5$, including the ABC transporter detector (F1 0.95).
Most detectors use iteration 1, where concepts are most concentrated.

\paragraph{Scan and evidence.}
We scan about 372{,}000 Swiss-Prot proteins of length 30 to 510 with standard amino acids, leaving out the 10{,}000 used to pick detectors.
We flag a protein for a concept only if it lacks that annotation. For a site, one predicted residue suffices. For a region, the minimum number of predicted residues is half the median annotated length for that concept, capped at ten residues.
We use MMseqs2 \citep{steinegger2017mmseqs2} to find Swiss-Prot homologs with identity $\geq 0.4$ and query coverage $\geq 0.5$. A homolog supports a candidate if it carries the annotation at the aligned residue.
We also check the InterPro, Pfam and PROSITE signatures \citep{blum2025interpro}. We count the best matching signature as support if the protein carries it and its protein-level F1 for the concept across Swiss-Prot is at least 0.7.
For comparison, we also check 2{,}000 proteins per concept that lack the annotation and where the detector stays silent.

\begin{table}[t]
\caption{\textbf{Combining features yields more candidates with independent support.} We compare both detector types on 42 concepts across about 372{,}000 Swiss-Prot proteins. A candidate is a protein--concept pair flagged by a detector but missing the annotation. Support comes from a homolog annotated at the aligned residue or a matching protein signature.}
\label{tab:scan}
\centering
\small
\begin{tabular}{@{}lcc@{}}
\toprule
 & Single feature & 1--8 features\\
\midrule
Candidates & 45{,}639 & 38{,}035\\
\quad with support & 2{,}854 (6.3\%) & 3{,}971 (10.4\%)\\
Candidates (signature F1 $\geq 0.7$) & 13{,}490 & 8{,}549\\
\quad with support & 660 (4.9\%) & 709 (8.3\%)\\
\bottomrule
\end{tabular}
\end{table}

Candidates are supported far more often than unflagged proteins (for leucine-rich repeats (LRR), 74\% against 0\%).
Candidates from detectors that combine features are also supported more often than those from single features (10.4\% against 6.3\%, \cref{tab:scan}), as the spread of concepts over features predicts.
Feature f/7229 fires at iteration 1 on lipobox cysteines (F1 0.83), where bacterial lipoproteins attach their membrane anchor.
Its detector fires on 181 bacterial proteins that carry a canonical lipobox ([LVI][ASTVI][GAS]C) within the first 40 residues but lack the annotation.
The lipoprotein profile \href{https://prosite.expasy.org/PS51257}{PROSITE PS51257} marks 44\% of them, against 0.5\% of the motif-carrying proteins where the detector stays silent (\cref{app:extra}).

\paragraph{Time split.}
To test whether the detectors predict future annotations, we retrain them on Swiss-Prot 2020\_01 and scan proteins whose sequences have remained unchanged.
We exclude binding sites because their annotation format changed in 2022. To avoid counting renamed annotations, we exclude hits where the 2020 entry already had an annotation of the same type at that position.
By release 2026\_04, the annotation had appeared somewhere in the protein for 1{,}223 of 36{,}358 flagged protein--concept pairs (3.4\%) and 4 of 60{,}000 unflagged pairs (0.007\%), a roughly 500-fold difference.
For 1{,}138 flagged pairs (3.1\%), the annotation covered a predicted residue. We count these as confirmed predictions.
Curators based 86 of the 1{,}138 confirmed annotations on experiments and most others on sequence analysis or similarity, yet homology transfer from 2020 anticipates only 227 of them (\cref{app:extra}).

\paragraph{Baselines.}
We compare the SAE detectors with two baselines built the same way (\cref{tab:baselines}).
Neuron detectors use at most eight standardized dimensions of the update instead of SAE features, and a dense probe uses all 960 dimensions.
At the same budget of eight inputs, neuron detectors reach test F1 $\geq 0.5$ on half as many concepts, and their candidates are supported and confirmed half as often.
The dense probe reaches this F1 on more concepts, yet later curation confirms its candidates no more often than those of the SAE detectors.
The two also find different annotations: of 20{,}234 supported candidates in their union, 4{,}253 come only from the SAE detectors.
Unlike the dense probe, an SAE detector shows its features, so its errors can be traced, for example to related families that share a feature (\cref{app:extra}).

\paragraph{Limitations.}
About nine in ten candidates lack independent support, mostly transmembrane, disulfide and cofactor-binding sites without an InterPro signature.
We did not run signal-peptide or transmembrane predictors (SignalP, DeepTMHMM), tested no candidate in the lab, and controlled homology only within the evaluation set.

\section{Additional Results}
\label{app:extra}

\paragraph{Drift across iterations.}
While the iterations of recAMPLIFY share one space, the space is not static.
The SAE of the first iteration reconstructs the fourth with FVU 0.60 and the third with 0.36, so the update directions drift gradually from iteration to iteration.
Standardizing each iteration with its own mean and scale does not create this sharing.
Instead, each per-iteration SAE standardizes another iteration's update with the mean and scale of its own training iteration, so differences in mean and size count as error.
Cross-iteration FVU on the original scale is then 0.57 in recAMPLIFY against 1.09 in AMPLIFY.
Even without any SAE or standardization, the 128 directions in which one iteration's raw updates are largest capture 81\% as much of another iteration's summed squared norm as that iteration's own top directions do.
In AMPLIFY they capture 60\% (300{,}000 evaluation residues).

\paragraph{Feature reuse across iterations.}
A shared SAE could reconstruct every iteration well by giving each iteration its own part of the dictionary.
We therefore ask whether its features fire at several iterations.
We encode the same 100{,}000 evaluation tokens at every iteration with the shared SAE and record how each feature's summed activation splits among the four iterations.
\Cref{tab:reuse} gives the effective number of iterations per feature, which is the exponential of the entropy of this split, weighted by activation.
It also gives the share of activation carried by features that put at least 90\% of their activation at one iteration.
Overlap compares two iterations by summing, over features, the smaller of their shares of each iteration's activation, so 1 means identical usage.
Such single-iteration features carry 1--4\% of the activation in Ouro-1.4B, Recurrent-TinyLlama and recAMPLIFY, against 83\% in SmolLM2, 82\% in TinyLlama and 30\% in AMPLIFY.
The shared SAEs of the non-looped models thus split their dictionaries between layer groups, whereas those of the looped models reuse the same features.
Ouro's first iteration reads the token embedding and uses partly different features from the later three (overlap 0.17 to 0.34 in both sizes).
Its iterations 2 to 4 overlap by 0.68 to 0.92 in Ouro-1.4B and by 0.81 to 0.96 in Ouro-2.6B.
In each pair of models, the least similar pair of looped iterations still overlaps more than the most similar pair of non-looped layer groups (0.19 against 0.12, 0.92 against 0.11, and 0.58 against 0.50).

\begin{table}[ht]
\caption{\textbf{The shared SAEs of looped models reuse their features across iterations, while those of non-looped models split them between layer groups.} Statistics of each model's shared SAE on 100{,}000 evaluation tokens (residues for proteins), encoded at all four iterations or layer groups. Effective iterations: activation-weighted mean of the exponential entropy of each feature's activation over iterations (1 to 4). Single-iteration share: share of activation in features with at least 90\% of their activation at one iteration. Overlap: mean over the six pairs of iterations, and its values for the least and the most similar pair.}
\label{tab:reuse}
\centering
\small
\setlength{\tabcolsep}{3pt}
\begin{tabular}{@{}lcccccc@{}}
\toprule
Model & Looped & Eff.\ iter. & Single-iter. & Overlap & Least similar & Most similar\\
\midrule
Ouro-1.4B & yes & 2.92 & 3.6\% & 0.51 & 0.19 & 0.92\\
SmolLM2-1.7B & no & 1.34 & 82.7\% & 0.08 & 0.05 & 0.12\\
Ouro-2.6B & yes & 2.87 & 14.0\% & 0.53 & 0.17 & 0.96\\
\midrule
Recurrent-TinyLlama & yes & 3.96 & 1.0\% & 0.96 & 0.92 & 1.00\\
TinyLlama-1.1B & no & 1.34 & 81.7\% & 0.07 & 0.03 & 0.11\\
\midrule
recAMPLIFY-1m & yes & 3.64 & 0.9\% & 0.74 & 0.58 & 0.89\\
AMPLIFY-350M & no & 2.42 & 29.6\% & 0.35 & 0.28 & 0.50\\
\bottomrule
\end{tabular}
\end{table}

\paragraph{The loop writes removed features back.}
\Cref{tab:writeback} gives the statistics behind the write-back result of \cref{sec:contraction}.
After a concept removal at iteration $k$, we encode the next iteration's write with the same shared SAE and compare it with the unperturbed run.
In recAMPLIFY, and in Ouro after iterations 2 and 3, the removed features carry 84\% to 100\% of what the next iteration restores.
After a first-pass removal in Ouro, the next update restores 89\% of the missing component. The original eight features account for only a quarter of that recovery, consistent with the low overlap between the first and later passes (\cref{tab:reuse}).
Recurrent-TinyLlama also restores 78\% to 79\% of the missing input, yet the removed features carry only 2\% to 14\% of this, so its repair uses other directions.

In all three non-looped models, the removed features barely return, at most 0.16 of their removed activation.
Frequency-matched random features removed at iterations 2 and 3 are also written back through themselves in Ouro and recAMPLIFY (shares 0.74 to 0.86), so the repair is not specific to concepts.

\begin{table}[ht]
\caption{\textbf{How much of the missing component do the same eight features write back?} We remove eight features at iteration or group $k$ (\cref{tab:ablation}) and encode the next update with the same shared SAE. Re-activation measures the increase in their activation relative to the amount removed. Restored measures how much of the missing input the change in the next update restores along the missing direction. Via removed features counts only the contribution of those eight features. For each concept, Share gives the fraction of the restored component that comes from those eight features. Orthogonal gives the fraction of the update change's squared norm perpendicular to the missing direction. We report medians over 36 text or 66 protein concepts.}
\label{tab:writeback}
\centering
\small
\setlength{\tabcolsep}{3pt}
\begin{tabular}{@{}llccccc@{}}
\toprule
Model & $k$ & Re-activation & Restored & Via removed feat. & Share & Orthogonal\\
\midrule
Ouro-1.4B & 1 / 2 / 3 & 0.44 / 1.67 / 1.98 & 0.89 / 1.01 / 1.01 & 0.22 / 0.85 / 0.87 & 0.25 / 0.84 / 0.86 & 0.50 / 0.07 / 0.04\\
SmolLM2-1.7B & 1 / 2 / 3 & 0.04 / 0.11 / 0.00 & 0.29 / 0.42 / 0.20 & 0.06 / 0.17 / 0.00 & 0.17 / 0.40 / 0.00 & 0.93 / 0.91 / 1.00\\
\midrule
Recurrent-TinyLlama & 1 / 2 / 3 & 0.03 / 0.01 / 0.01 & 0.79 / 0.78 / 0.78 & 0.12 / 0.02 / 0.02 & 0.14 / 0.02 / 0.02 & 0.74 / 0.75 / 0.75\\
TinyLlama-1.1B & 1 / 2 / 3 & 0.00 / 0.16 / 0.00 & 0.35 / 0.37 / $-0.08$ & 0.00 / 0.16 / 0.00 & 0.00 / 0.47 / 0.00 & 0.95 / 0.93 / 1.00\\
\midrule
recAMPLIFY-1m & 1 / 2 / 3 & 0.59 / 0.41 / 0.26 & 0.80 / 0.56 / 0.39 & 0.69 / 0.54 / 0.38 & 0.90 / 0.97 / 1.00 & 0.54 / 0.71 / 0.86\\
AMPLIFY-350M & 1 / 2 / 3 & 0.00 / 0.00 / 0.00 & 0.01 / 0.02 / 0.28 & 0.02 / 0.00 / 0.00 & 0.18 / 0.04 / 0.00 & 0.99 / 1.00 / 0.96\\
\bottomrule
\end{tabular}
\end{table}

\paragraph{Ablations in detail.}
For 81\% of concepts in recAMPLIFY, and for none in AMPLIFY, less than half of the removal made at iteration 1 survives iteration 2.
At matched perturbation sizes, the loss increase in AMPLIFY is 26 times that in recAMPLIFY at the first group or iteration and five times as large at the second.
Later iterations repair less: 63\% of an iteration-3 ablation survives iteration 4 (AMPLIFY 71\%), and the two models then differ by only 1.3 to 1.5 times in $\Delta$CE at matched size.
After an all-iteration ablation, 61\% of the removal survives the last iteration.
The all-iteration ablation raises the loss more on concept residues than on other residues of the same proteins (0.104 against 0.034, \cref{tab:ablation}).
It raises the loss more than removing random features does in all three draws for 61 of the 66 recAMPLIFY concepts and for all 36 Ouro concepts.
Over the four iterations, it removes more than the unperturbed run contains for 63 of the 66 recAMPLIFY concepts and for all 36 Ouro concepts.

\begin{figure*}[t]
\centering
\includegraphics[width=\linewidth]{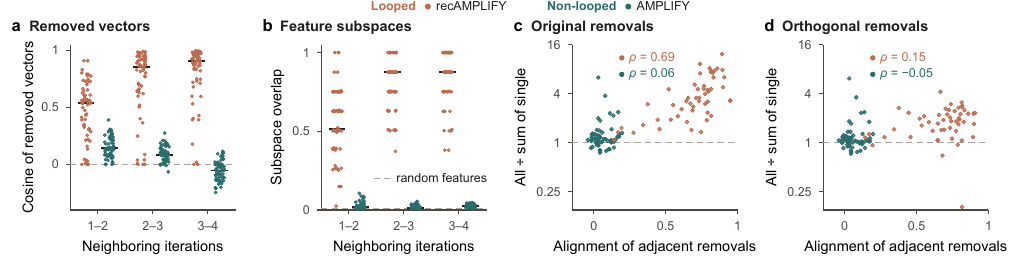}
\caption{\textbf{In recAMPLIFY, closer alignment of removal vectors predicts a larger superadditivity ratio. The median ratio remains above one even for orthogonal removals.}
(a)~Cosine between the vectors removed at neighboring iterations for each of the 66 protein concepts, with bars at the medians.
(b)~Overlap of the subspaces spanned by the eight concept features at neighboring iterations, where 1 means the same subspace.
(c)~Ratio of the all-iteration to the summed single-iteration loss increase against the mean cosine in (a), with Spearman $\rho$.
(d)~The same with each iteration's removal made orthogonal to the earlier ones.
Panels c and d leave out four ratios $\le 0$ and concepts whose single-iteration effects sum to less than 0.005 nats.}
\label{fig:geometry}
\end{figure*}

\paragraph{Why ablations are superadditive.}
\Cref{fig:geometry} shows the geometry behind the superadditivity of \cref{tab:ablation}.
In recAMPLIFY, the vectors removed at adjacent iterations are aligned (median cosine 0.74 over concepts), because the iterations reuse the same features.
On average 55\%, 79\% and 84\% of a concept's eight features at one iteration are selected again at the next, and their decoder subspaces overlap by 0.75 (random features: 0.01).
In AMPLIFY, whose layer groups have separate dictionaries, the removed vectors are nearly orthogonal (0.04) and the subspaces overlap by 0.02.
Across concepts, alignment predicts the superadditivity ratio in recAMPLIFY (Spearman $\rho = 0.69$, $p < 10^{-7}$) but not in AMPLIFY ($\rho = 0.06$).
With orthogonal removals, the relation vanishes ($\rho = 0.15$, $p = 0.30$) while the median ratio stays at 1.8, against 1.07 in AMPLIFY.
Alignment helps explain why the ratio varies across concepts. Recomputing the removal at each iteration also changes its size (\cref{tab:jointloss}).

\paragraph{Spreading of concepts.}
\Cref{tab:dispersion} collects the statistics behind the spreading of concepts in \cref{sec:dispersion}.
Averaged over concepts, a dense probe on the state reaches F1 0.14 on the prelude output, 0.33 after iteration 1, and 0.33, 0.31 and 0.30 after the next three.
For the ABC transporter domain, it rises from 0.13 on the prelude to 0.98 after iteration 1.
Unlike domain and family identity, local properties such as transmembrane segments, signal peptides and disorder are already readable from the prelude (probe F1 0.82, 0.77, 0.77).
Two statistics are specific to the looped model, and both show that later iterations maintain a representation set up in the first.
The probe on the update drops by 13\% from the first to the later iterations (AMPLIFY $+2\%$).
More concepts also reach their best single-feature F1 at the first iteration (23 against 11, whereas AMPLIFY has 14 against 26).

\begin{table}[ht]
\caption{\textbf{Concepts spread over more features with depth in both model types.} Probe and sparse-probe F1 on 158 concepts, with splits by 30\% identity clusters. Ratios compare iterations (groups) 2 to 4 with iteration 1. ``$n$ features / probe'': mean ratio of $n$-feature sparse-probe F1 to update-probe F1.}
\label{tab:dispersion}
\centering
\small
\setlength{\tabcolsep}{3pt}
\begin{tabular}{@{}lcc@{}}
\toprule
 & recAMPLIFY & AMPLIFY-350M\\
\midrule
Update-probe F1, iter.\ 2--4 vs.\ 1 & $-13\%$ & $+2\%$\\
Single-feature F1, per residue & $-22\%$ & $-19\%$\\
1 feature / probe, iter.\ 1 $\to$ 2--4 & $0.63 \to 0.50$--$0.65$ & $0.72 \to 0.48$--$0.58$\\
8 features / probe, iter.\ 2--4 & $0.86$--$0.97$ & $0.84$--$0.89$\\
Concepts best at iter.\ 1 / later & 23 / 11 & 14 / 26\\
\bottomrule
\end{tabular}
\end{table}

\paragraph{Sublayer decomposition.}
\phantomsection\label{app:sublayer}
\Cref{tab:sublayer} lists the attention and MLP terms of persistence (\cref{sec:interventions}) that \cref{sec:where} summarizes.
For a random direction in recAMPLIFY, the MLP terms of the ten core layers are $-0.21$, $-0.16$ and $-0.10$ in the first three and $-0.03$ to $-0.07$ in the others.
The MLPs also subtract a component along the input state in the clean run.
In recAMPLIFY, attention restores the clean state ($+0.95$ against $-0.55$ from the MLPs).
It also restores 24\% of a removed concept but shrinks a random direction by only 4\%, since a concept can be inferred again from its sequence context.
In Ouro, an iteration keeps only 43--46\% of the clean state before the final RMSNorm, which then scales the state up by about 2.3.
Both looped models are selective: the retention ratio, the share of a random perturbation kept divided by the share of the clean state kept, is 0.13 in recAMPLIFY and 0.07 to 0.15 in Ouro.
It is 0.54 in AMPLIFY and 0.57 or more in SmolLM2.

\paragraph{Holding sublayers fixed.}
\phantomsection\label{app:freeze}
For \cref{fig:freeze}, we run each model once without a perturbation and store the output of every attention and MLP sublayer of the next iteration or layer group.
In the perturbed run, the held sublayers add these stored outputs instead of their own, while all other sublayers run as usual.
Persistence is then measured as in \cref{eq:persist}, pooled over tokens or residues.
In recAMPLIFY, holding the MLPs of iteration 3 instead of iteration 2 gives the same result.
A concept removal made at iteration 2 keeps 25\% after iteration 3, 101\% with the MLPs held and 45\% with attention held.
Holding only the MLPs of core layers 1 and 2 leaves 37\% of a concept removal and 32\% of a random direction, against 18\% and 28\% for layers 9 and 10.
In Ouro, holding the MLPs of the first 6 of 24 layers leaves 27\%, 34\% and 39\% of a random perturbation made after iterations 1, 2 and 3.
Holding the last 6 leaves 5 to 6\%, the same as with no sublayer held.
In AMPLIFY, holding the MLPs lowers persistence slightly (98\% to 88\%) because they enlarge a concept removal rather than repair it (\cref{tab:sublayer}).
In SmolLM2, the median token keeps 24\% of a random direction and 92\% with the MLPs held.
The pooled share, which weights tokens by the size of their perturbation, is 74\% and 97\%.

\paragraph{Beyond the trained depth.}
Beyond its four trained iterations, the norm of recAMPLIFY's state grows steadily from 407 at iteration 4 to 1{,}350 at iteration 8, and its SAE degrades (FVU 0.34 to 0.59).
The fraction of eigenvalues below 0.5 in the symmetric part of the Jacobian falls from 59\% after iteration 4 to 19\% after iteration 7.
For a random perturbation a quarter of the update's size, the retention ratio climbs from 0.11 to 0.70, close to the non-looped control.
The change per iteration levels off at a norm of 250 to 280.
Ouro's shared SAE keeps FVU 0.27 to 0.32 on iterations 5 to 8, which Ouro last ran in its first pretraining stage.
Of a random perturbation 30\% the size of the state, 5--10\% is left after every iteration, including iterations 5 to 7, and of one 60\% the size, 6--20\%.
The state still moves, with a relative change of 0.08 at iteration 8.
The small loss rise of Ouro beyond iteration 4 agrees with the downstream drop reported for more iterations \citep{zhu2025ouro,yang2026stars}.
Random-depth training \citep{geiping2025huginn,logan2026pertoken}, rectified feedback \citep{li2026rectified} or spectral constraints \citep{prairie2026parcae,yang2026stars} may keep recAMPLIFY repairing beyond its trained depth.

\paragraph{Detectors and scan in detail.}
Compared with a first set of single-feature detectors (42 concepts), the multi-feature detectors raise test F1 on 27 of 34 comparable concepts, for example from 0.57 to 0.95 for the ABC transporter domain.
The final set covers 51 concepts, 12 of which keep a single-feature detector.
Most detectors read iteration 1 (39 of 51), where concepts are most concentrated.
The multi-feature detectors propose fewer candidates than the single-feature ones, and more of them are supported (\cref{tab:scan}).
The nine concepts that only they cover include disordered regions, whose annotation in Swiss-Prot is inconsistent.
Nearly all candidates for the G1, G3 and G4 motifs of GTPases are supported.
On the full scan, residue precision reaches 0.96 to 0.97 for the Homeobox, ABC transporter, Radical SAM and protein kinase domains.
Transit peptide candidates are supported in 28--35\% of cases, against 8\% of controls.
Of the 2{,}924 scanned bacterial proteins with a canonical lipobox in their first 40 residues, 36\% are annotated lipoproteins, against 85\% of those where the lipobox detector fires.
The detector thus reads more than the motif, such as a hydrophobic stretch before the cysteine (mean hydropathy $\geq 1.6$), which 98\% of its unannotated hits have and 30\% of the other unannotated proteins.
The lipoprotein PROSITE profile PS51257 marks 91.5\% of annotated lipoproteins and 0.44\% of all proteins.
It marks 79 of the 181 unannotated hits, none of which carries the Lipoprotein keyword.
In the time split, 1{,}223 candidates (3.4\%) gain the annotation anywhere in the protein and 1{,}138 (3.1\%) at a predicted residue.
Across 16 shared concepts, later annotations confirm 3.8\% of SAE predictions and 1.6\% of neuron predictions (95\% interval for the difference, 0.6 to 2.5 percentage points).
On 39 concepts shared by SAE detectors and the dense probe, 22.3\% of current SAE candidates and 28.6\% of dense-probe candidates have independent support (difference, $-14$ to $-0.3$ percentage points).

\paragraph{Transfer baselines in the time split.}
We compare the time-split candidates with two predictors that use only the 2020\_01 release (\cref{tab:transfer}).
Homology transfer predicts a concept at the residues that align to an annotated residue of a 2020\_01 homolog, using the MMseqs2 settings of the support check.
Its predictions are confirmed half as often as the SAE candidates, and it anticipates only 227 of their 1{,}138 confirmations.
Only 60 of its own 287 confirmations are annotations that the detectors miss.
Signature transfer predicts a concept for every protein that lacks it but carries the InterPro, Pfam or PROSITE signature that best matches it in 2020\_01.
Its predictions gain the annotation in 0.42\% of cases, against 3.4\% of the SAE candidates, and they include only 18 of the 1{,}223 SAE candidates that gain it.
On the 24 concepts with a signature of F1 $\geq 0.7$, mostly domains, signature transfer is more precise (1.6\% against 0.8\%).
These concepts gain few annotations, however, with 13 for signature transfer and 44 for the SAE detectors.
Most SAE confirmations are disulfide bonds, transmembrane segments and transit peptides, which no signature marks with F1 above 0.2.

\begin{table}[ht]
\caption{\textbf{SAE detectors predict annotations missed by transfer from Swiss-Prot 2020\_01.} We evaluate 30 concepts on proteins whose sequences have not changed since that release. The two confirmation rates count new annotations at a predicted residue and anywhere in the protein, respectively. The last column counts protein--concept pairs confirmed for both methods, using the residue criterion for homology transfer and the protein criterion for signature transfer.}
\label{tab:transfer}
\centering
\small
\setlength{\tabcolsep}{3pt}
\begin{tabular}{@{}lccc@{}}
\toprule
 & Predictions & Confirmed (residue / protein) & Shared with SAE\\
\midrule
SAE detectors & 36{,}358 & 3.1\% / 3.4\% & --\\
Homology transfer & 18{,}880 & 1.5\% / 2.0\% & 227 of 1{,}138\\
Signature transfer & 5{,}184 & -- / 0.42\% & 18 of 1{,}223\\
Unflagged proteins & 60{,}000 & -- / 0.007\% & --\\
\bottomrule
\end{tabular}
\end{table}

\paragraph{Where detectors err.}
Single-feature detectors fire on related families that share a feature, and 81\% of bHLH false hits fall in bZIP domains (5.5-fold enrichment).
Likewise, 56\% of Homeobox false hits fall in HTH or Myb-type regions, and 30\% of RING false hits in other zinc fingers.
The dictionary itself separates these families, with AUROC 0.96 to 1.00 on held-out clusters.
At iteration 1, one to eight features tell bHLH from bZIP, Homeobox from Myb-type HTH, and RING from PHD and LIM.
This is close to a dense probe and above a baseline that sees five residues on either side (0.73 to 0.86).
Half of the unsupported transmembrane candidates (51\%) fire on signal or transit peptides, whose hydrophobic cores resemble membrane helices.
Using the hydropathy scale of \citet{kyte1982hydropathy}, we find a window with mean hydropathy $\geq 1.6$ in 55\% of the rest, against 76\% of annotated segments and 5\% of random regions.

\begin{table}[t]
\caption{\textbf{Swiss-Prot 2026\_04 confirms predictions from SAE detectors and dense probes at similar rates, about twice the rate for neuron detectors. Dense probes detect more concepts.} SAE and neuron detectors use up to eight features or standardized update dimensions, respectively. Dense probes use all 960 dimensions. We train on current labels for 125 concepts and use only 2020\_01 labels for the time split. For each shared concept, we match the number of top-ranked candidates across methods. We pool these candidates to compute rates and report 95\% bootstrap intervals over concepts in the text.}
\label{tab:baselines}
\centering
\small
\setlength{\tabcolsep}{3.5pt}
\begin{tabular}{@{}lccc@{}}
\toprule
 & SAE & Neuron & Dense\\
\midrule
Concepts with test F1 $\geq 0.5$ & 40 & 19 & 49\\
Mean test F1 & 0.336 & 0.193 & 0.417\\
Support rate, 18 shared concepts & 0.114 & 0.057 & 0.123\\
Confirmed later, 16 shared concepts & 0.038 & 0.016 & 0.034\\
\midrule
Support rate, SAE vs.\ dense (39) & 0.223 & -- & 0.286\\
Confirmed later, SAE vs.\ dense (30) & 0.040 & -- & 0.038\\
\bottomrule
\end{tabular}
\end{table}

\section{Text Concepts}
\label{app:textconcepts}

The text concepts come from labels that do not depend on either model.
spaCy 3.8 with the \texttt{en\_core\_web\_lg} pipeline tags 6{,}000 FineWeb-Edu documents not used by the SAEs or perturbation analyses.
It assigns 17 universal parts of speech and 18 named-entity types.
Python's \texttt{tokenize} module labels 844 windows of 512 tokens from 373 files of the Python 3.12 standard library with seven token types.
A token carries a concept when it shares a non-whitespace character with a labeled word, and each prose document keeps its first 512 tokens.
Because Ouro and SmolLM2 share a tokenizer, both see the same labeled tokens.
We keep the 40 concepts with at least 2{,}000 tokens and split the documents at random into a selection half and a test half.
At each iteration, we select the eight features with the largest SMD on the selection half, against the other tokens of the same kind of text, prose or code.
A logistic regression on these eight features is trained on 300 selection documents of each kind and scored on 300 test documents.
The 36 concepts that reach test F1 $\geq 0.3$ at some iteration are the same in Ouro and SmolLM2.
For each concept, we take 40 test documents that contain it, the same for both models, and record the next-token prediction loss at each concept token.
The loss comes from the final output, which Ouro makes after iteration 4.
Features are removed at every position except the first four, as in the other text analyses.
Ouro uses its shared SAE and SmolLM2 uses its per-group SAEs, as recAMPLIFY and AMPLIFY do.
For every group of text concepts, repeated ablations produce superadditive loss increases in Ouro and nearly additive increases in SmolLM2 (\cref{tab:textconcepts}).
Ouro keeps less of an iteration-1 removal than SmolLM2 for all 36 concepts, and its ratio is larger for 33.

\begin{table}[ht]
\caption{\textbf{Across all three groups of text concepts, Ouro repairs single removals and shows superadditive loss increases under repeated ablation.} Concept ablations as in \cref{tab:ablation}, pooled within each group, with 95\% bootstrap intervals over concepts for the ratio of all-iteration to summed single-iteration $\Delta$CE. Orth.: the same ratio when each iteration's removal is made orthogonal to earlier ones.}
\label{tab:textconcepts}
\centering
\small
\setlength{\tabcolsep}{3pt}
\begin{tabular}{@{}lcccccc@{}}
\toprule
 & \multicolumn{3}{c}{Ouro-1.4B} & \multicolumn{3}{c}{SmolLM2-1.7B}\\
\cmidrule(lr){2-4}\cmidrule(l){5-7}
Concepts & Ratio & Orth. & $\pi_1$ / $\pi_2$ & Ratio & Orth. & $\pi_1$ / $\pi_2$\\
\midrule
Parts of speech (16) & 2.5 [1.8, 3.1] & 2.1 & 0.49 / $-0.04$ & 1.01 [0.90, 1.15] & 1.02 & 1.10 / 0.53\\
Named entities (13) & 3.2 [2.3, 4.7] & 3.1 & 0.15 / $-0.03$ & 0.97 [0.91, 1.10] & 0.97 & 0.64 / 0.48\\
Python tokens (7) & 4.6 [3.8, 7.4] & 3.2 & 0.13 / $-0.03$ & 1.11 [1.05, 1.18] & 1.06 & 0.48 / 0.61\\
All (36) & 3.4 [2.7, 4.1] & 2.8 & 0.23 / $-0.03$ & 1.05 [0.96, 1.13] & 1.03 & 0.83 / 0.55\\
\bottomrule
\end{tabular}
\end{table}

\section{A Larger Looped Model}
\label{app:ouro26}

Ouro-2.6B loops 48 layers of width 2048 four times and is trained the same way as Ouro-1.4B \citep{zhu2025ouro}.
We repeat the text analyses on it with the same data, SAE sizes and 36 concepts.
All results from the smaller model hold (\cref{tab:ouro26}).
An SAE leaves 0.26 more of another iteration's variance unexplained than of its own, and the shared SAE scores higher on loss recovered than the per-iteration SAEs.
Only 18\% of a concept removal survives the next iteration.
Removing concept features at all iterations raises the loss 4.8 times as much as the single removals combined, and 155 times as much as removing random features.
Both kinds of SAE recover less loss than in Ouro-1.4B, since dictionaries of the same size now reconstruct a larger model.

\begin{table}[ht]
\caption{\textbf{A larger Ouro shares one feature space and repairs removed features.} Measures as in \cref{tab:shared,tab:ablation} for the first SAE seed, with 95\% bootstrap intervals over the 36 text concepts in brackets.}
\label{tab:ouro26}
\centering
\small
\setlength{\tabcolsep}{3pt}
\begin{tabular}{@{}lcc@{}}
\toprule
 & Ouro-1.4B & Ouro-2.6B\\
\midrule
FVU own / cross & 0.262 / 0.505 & 0.252 / 0.507\\
LR shared / per-iteration & 0.810 / 0.782 & 0.492 / 0.388\\
$\Delta$CE, one iteration (1/2/3/4) & .11/.002/.007/.32 & .085/.009/.010/.69\\
$\Delta$CE, all iterations & 1.51 [1.09, 1.97] & 3.84 [2.80, 4.93]\\
\quad random features / other tokens & 0.012 / 0.22 & 0.025 / 0.75\\
$\pi_k$, concept features ($k=1/2/3$) & 0.23 / $-0.03$ / $-0.04$ & 0.18 / $-0.03$ / $-0.04$\\
$\pi_1$, random features / direction & 0.15 / 0.03 & 0.03 / 0.004\\
All iterations $\div$ sum of single & 3.4 [2.7, 4.1] & 4.8 [4.1, 6.0]\\
\quad orthogonal removals & 2.8 [2.2, 4.2] & 2.3 [1.7, 4.6]\\
\bottomrule
\end{tabular}
\end{table}

\section{Looped Models Built from TinyLlama and OLMo-2}
\label{app:tinyllama}

Recurrent-TinyLlama turns the non-looped TinyLlama-1.1B into a looped model \citep{mcleish2025teaching,zhang2024tinyllama}.
It keeps four of TinyLlama's layers as a prelude, eight as a looped core and four as a coda, and is trained to run the core four times.
At the start of every iteration, a linear adapter merges the state with the input embedding, as in Huginn \citep{geiping2025huginn}.
The two models share their tokenizer and starting weights, which makes them the closest text counterpart of the protein pair.
We split TinyLlama's last 20 layers into four groups of five and repeat the text analyses with the same data, SAE sizes and 36 concepts.
Persistence is measured on the outgoing state of each iteration.
We add random perturbations inside the core, after the adapter, so they meet the same kind of layers as in a TinyLlama group.

Both findings from the main text hold (\cref{tab:tinyllama}).
An SAE trained on one iteration explains the other iterations almost as well as its own (FVU 0.23 against 0.21).
An SAE trained on one TinyLlama group explains the other groups poorly (0.89 against 0.17).
The shared SAE recovers as much loss as the four per-iteration SAEs, whereas in TinyLlama it recovers 0.03 less.
Only 5\% of a concept removal survives the next iteration, against 61 to 121\% after a TinyLlama group.
Inside the recurrent core, 22\% of a random perturbation remains along its original direction after each pass. In TinyLlama, the corresponding value is 43\% after the first group and over 90\% after later groups.
Fixing the recurrent core's MLP outputs at their clean values raises persistence to 92\%. Fixing attention outputs raises it to 24\%.
Concept features raise the loss 114 times as much as random features that fire as often, against 46 times in TinyLlama.

In Recurrent-TinyLlama, the largest single-pass effect comes at the last iteration.
Ablating iteration 1, 2 or 3 alone raises loss by at most 0.002, compared with 0.077 at iteration 4 and 0.096 across all four.
The superadditivity ratio is 1.20, compared with 1.07 in TinyLlama. Making each removal orthogonal to the earlier ones brings the ratio to 0.96.
In Ouro and recAMPLIFY, a larger share of each removal survives the next iteration, and the ratio reaches 3.4 and 4.2.

\paragraph{Two routes of repair.}
How much of a perturbation reaches the next core, and how much does the core cancel (\cref{tab:routes})?
In Ouro, RMSNorm nearly doubles the component along the original removal direction. The next core cancels most of it after a first-pass removal and slightly overshoots after removals on passes 2 and 3.
The original features account for 25\%, 84\% and 86\% of the restored component, respectively (\cref{tab:writeback}).
recAMPLIFY passes its state on unchanged, so its repair also runs through the core.
Its input term $e$ is added again before every iteration, but the repair does not depend on it.
When the $e$ added before iteration 2 lacks the part of $P(x)$ that differs between residues, 11\% of the removal remains.
When we also remove this part from the earlier copy of $e$ carried by the state, 9\% remains.
The adapter of Recurrent-TinyLlama instead passes on only 5\% to 7\% of a removal, and only 8\% of the unperturbed state itself.
Two thirds of the next iteration's input come from the input embedding, and the core cancels another 1\% to 2\%.
Recurrent-OLMo, built the same way from OLMo-2-0425-1B \citep{mcleish2025teaching,olmo2024olmo2}, behaves alike.
Its adapter passes on 3\% to 5\% of a removal, and 78\% of the next iteration's input comes from the embedding.
Its iterations also share one feature space: an SAE trained on one iteration leaves 0.30 of another's variance unexplained and 0.27 of its own, against 0.87 and 0.28 in OLMo-2.
In Ouro and recAMPLIFY, repeated ablation removes features again as the core writes them back. The joint loss increase is 3.4 times the sum of the four single-pass increases in Ouro and 4.2 times that sum in recAMPLIFY.
In the two models with adapters, little remains for the core to restore. The ratios are 1.20 in Recurrent-TinyLlama and 1.16 [1.11, 1.20] in Recurrent-OLMo.

\begin{table}[ht]
\caption{\textbf{Ouro's RMSNorm nearly doubles the component along the removal direction. The next core pass cancels most of it. In Recurrent-TinyLlama and Recurrent-OLMo, the adapter passes on just 3--7\% of the original component.} We use the removal before normalization or input mixing as the reference. Passed on measures how much reaches the next core input along the removal direction. Cancelled measures how much the core update offsets along that direction. Left is their difference for each concept. Unperturbed state gives the same measure as Passed on for the clean state. Embedding gives the norm of the embedding contribution relative to the next input norm. We report medians over 36 concepts (Ouro and Recurrent-TinyLlama) or 37 (Recurrent-OLMo) on concept tokens for removals at iterations 1, 2 and 3.}
\label{tab:routes}
\centering
\small
\setlength{\tabcolsep}{3pt}
\begin{tabular}{@{}lccccc@{}}
\toprule
Model & Passed on & Unperturbed state & Cancelled & Left & Embedding\\
\midrule
Ouro-1.4B & 1.88 / 1.99 / 1.96 & 0.65 / 1.36 / 1.65 & 1.63 / 2.02 / 2.02 & 0.26 / $-0.04$ / $-0.06$ & none\\
Recurrent-TinyLlama & 0.065 / 0.048 / 0.048 & 0.079 / 0.085 / 0.085 & 0.023 / 0.008 / 0.007 & 0.038 / 0.041 / 0.041 & 0.65--0.66\\
Recurrent-OLMo & 0.048 / 0.030 / 0.030 & 0.075 / 0.078 / 0.078 & 0.028 / 0.005 / 0.007 & 0.026 / 0.026 / 0.026 & 0.78\\
\bottomrule
\end{tabular}
\end{table}

\begin{table}[ht]
\caption{\textbf{A looped model built from TinyLlama shares one feature space and repairs removed features.} Measures as in \cref{tab:shared,tab:ablation,tab:textctl}, with 95\% bootstrap intervals over the 36 text concepts in brackets. A unit is an iteration, or for TinyLlama one of four groups of five layers. Random perturbations have one quarter of the update's norm. We average the results over two samples of 200 documents each.}
\label{tab:tinyllama}
\centering
\small
\setlength{\tabcolsep}{3pt}
\begin{tabular}{@{}lcc@{}}
\toprule
 & Rec.\ TinyLlama & TinyLlama\\
\midrule
Next-token CE & 2.62 & 2.18\\
FVU own / cross & 0.209 / 0.227 & 0.169 / 0.889\\
LR shared / per-unit & 0.979 / 0.980 & 0.926 / 0.956\\
$\Delta$CE, one unit (1/2/3/4) & .000/.001/.002/.077 & .006/.008/.031/.23\\
$\Delta$CE, all units & 0.096 [0.062, 0.153] & 0.30 [0.19, 0.43]\\
\quad random features / other tokens & 0.001 / 0.003 & 0.007 / 0.017\\
$\pi_k$, concept features ($k=1/2/3$) & 0.05 / 0.05 / 0.05 & 0.61 / 0.65 / 1.21\\
Random direction left ($k=1/2/3$) & 0.22 / 0.22 / 0.22 & 0.43 / 0.91 / 0.93\\
\quad MLPs / attention held ($k=1$) & 0.92 / 0.24 & 0.97 / 0.45\\
All units $\div$ sum of single & 1.20 [1.15, 1.29] & 1.07 [1.00, 1.16]\\
\quad orthogonal removals & 0.96 [0.89, 1.07] & 1.07 [1.00, 1.14]\\
\bottomrule
\end{tabular}
\end{table}

\section{Matched Controls}
\label{app:controls}

\paragraph{Depth.}
recAMPLIFY's first iteration ends after 12 layers (two prelude layers and ten core layers), whereas AMPLIFY's first layer group ends after 9.
We therefore split AMPLIFY-350M a second time, into layers 3--12 and 13--22, so both groups have ten layers, like recAMPLIFY's core, and end where its first two iterations end.
We then repeat every analysis involving only the first two iterations (\cref{tab:depthmatch}).
The per-group SAEs use the settings of \cref{app:details}, and the ablations use the same 66 concepts, proteins and eight features per concept.
For the superadditivity ratio, we restrict recAMPLIFY's ablations to iterations 1 and 2.
The regrouped AMPLIFY behaves like the original grouping on every measure, and its two groups need different dictionaries.
In AMPLIFY, the perturbation from group 1 persists almost unchanged along its original direction after group 2. The loss increases from the two ablations are nearly additive.
Over two iterations, recAMPLIFY's ratio is smaller than over four (1.57 against 4.2), because a removal at iteration 1 now meets only one later iteration.
With orthogonal removals that keep their size, it is 1.20, against 1.03 for AMPLIFY, with overlapping intervals.

\begin{table}[ht]
\caption{\textbf{Matching depth leaves the protein results unchanged.} recAMPLIFY's first two iterations against AMPLIFY-350M split into layers 3--12 and 13--22, with the same depth and number of layers, and against AMPLIFY's original first two groups (layers 3--9 and 10--16). $\pi_1$: fraction of the first removal remaining along its original direction after the second iteration or group. Ratio: $\Delta$CE when features are removed from both units (iterations or groups), divided by summed single-unit $\Delta$CE, aggregated over concepts as in \cref{tab:ablation}. Brackets give 95\% bootstrap intervals over 66 concepts.}
\label{tab:depthmatch}
\centering
\small
\setlength{\tabcolsep}{3pt}
\begin{tabular}{@{}lccc@{}}
\toprule
 & recAMPLIFY & \multicolumn{2}{c}{AMPLIFY-350M}\\
\cmidrule(l){3-4}
 & iterations 1--2 & layers 3--12 / 13--22 & layers 3--9 / 10--16\\
\midrule
Cross-iteration FVU & 0.40 & 0.74 & 0.75\\
$\pi_1$, concept features & 0.14 [.08, .21] & 1.01 [.97, 1.05] & 0.98\\
$\pi_1$, random features / direction & 0.22 / 0.19 & 0.84 / 0.93 & 0.70 / 0.87\\
$\pi_1$, random direction, $\frac{1}{10}$ state & 0.17 & 0.92 & 0.85\\
MLP / attention term, concept features & $-0.62$ / $-0.24$ & $+0.15$ / $-0.13$ & $+0.10$ / $-0.12$\\
$\Delta$CE, unit 1 / unit 2 / both & .0045 / .0035 / .016 & .14 / .15 / .31 & .19 / .16 / --\\
Both $\div$ sum of single & 1.57 [1.21, 1.87] & 1.07 [0.93, 1.25] & --\\
\quad orthogonal removals & 1.20 [0.88, 1.44] & 1.03 [0.92, 1.18] & --\\
\bottomrule
\end{tabular}
\end{table}

\begin{figure}[t]
\centering
\includegraphics{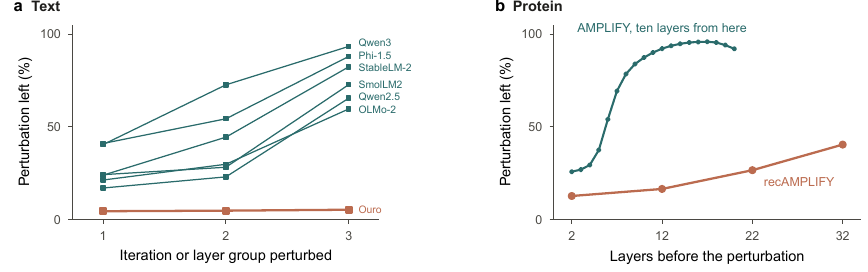}
\caption{\textbf{Neither depth nor the choice of control explains loop repair.} Share of a random perturbation left after the next iteration or layer group.
(a)~Perturbations a quarter the size of an update, median over tokens, in Ouro and six non-looped models split into four layer groups each (\cref{tab:textctl}).
(b)~Perturbations one tenth the size of the state, added after a given number of layers. Teal points show windows of ten consecutive AMPLIFY-350M layers, and terracotta points recAMPLIFY's iterations.
Values are means of two draws of documents or proteins.}
\label{fig:controls}
\end{figure}

\Cref{fig:controls}b extends the random-direction test to every window of ten consecutive AMPLIFY layers, with the perturbation scaled to one tenth of the state so that all depths are compared at the same relative size.
At every depth, recAMPLIFY's iteration keeps less: 0.13 against 0.26 after layer 2 and 0.17 against 0.92 after layer 12.
After layer 22 it keeps 0.27, against 0.92 for the deepest AMPLIFY window (layers 21--30).
Only AMPLIFY windows starting right after the prelude remove a large part of the perturbation's direction.
They write updates about eight times larger than the state they read.
Like every other window, they still enlarge the perturbation to 1.7 to 2.4 times its norm, whereas recAMPLIFY's iterations 2 to 4 shrink it to 0.66 to 0.98 times.

\paragraph{Depth in the text pair.}
One Ouro iteration has 24 layers, whereas each SmolLM2 group has 6.
To compare equal depths, we add up the sublayer terms of persistence (\cref{sec:interventions}) layer by layer through the next iteration or group.
This gives the share of a perturbation left after any number of layers in the next iteration.
Besides concept features and random directions, we remove the eight most active features at every token in the text models, regardless of concept.
After the first six layers of its next iteration, Ouro keeps 2 to 12\% of a perturbation, against 47 to 92\% after a whole six-layer group of SmolLM2 (\cref{tab:textdepth}).
Over the remaining 18 layers, the share left in Ouro stays below 12\%, except for the most active features removed at iteration 1, for which it rises to 22\%.
Conversely, SmolLM2 still keeps 62\% of a group-1 concept removal after the next three groups (18 layers), whereas one 24-layer Ouro iteration leaves 23\% (\cref{fig:teaser}c).

\begin{table}[ht]
\caption{\textbf{Ouro cancels much of a perturbation along its original direction in the first six layers of the next iteration.} Share of a perturbation made at iteration or group 1 / 2 / 3 left after the first six layers of Ouro's next iteration and after its 24-layer iteration (both before RMSNorm). For SmolLM2, it is the share left after its next six-layer group, and all shares are pooled over tokens. The random direction matches the size of the removal of the eight most active features at each token.}
\label{tab:textdepth}
\centering
\small
\setlength{\tabcolsep}{3pt}
\begin{tabular}{@{}lccc@{}}
\toprule
Perturbation & Ouro, 6 layers & Ouro, 24 layers & SmolLM2, 6 layers\\
\midrule
Eight most active features & 0.03 / 0.03 / 0.04 & 0.22 / 0.00 / $-0.01$ & 0.47 / 0.73 / 0.92\\
Eight random active features & 0.03 / 0.02 / 0.02 & 0.06 / 0.00 / 0.00 & 0.50 / 0.64 / 0.81\\
Random direction & 0.12 / 0.06 / 0.06 & 0.07 / 0.04 / 0.05 & 0.82 / 0.79 / 0.72\\
\bottomrule
\end{tabular}
\end{table}

\paragraph{More non-looped text models.}
We repeat the random-direction test of \cref{fig:freeze}a on five more non-looped text models of similar size: Qwen2.5-1.5B, Qwen3-1.7B-Base, OLMo-2-1B, StableLM-2-1.6B and Phi-1.5 \citep{qwen2025qwen25,yang2025qwen3,olmo2024olmo2,bellagente2024stablelm2,li2023phi15}, each split into four equal layer groups (\cref{tab:textctl}).
The perturbation is a quarter of the previous group's update and is added to the next group's input, on two draws of 200 FineWeb-Edu documents.
When we pool over tokens, as elsewhere in this paper, a few tokens with very large updates dominate the result in some models.
After group 1, Phi-1.5 keeps 91\% pooled but 41\% for the median token, and for Qwen2.5 the pooled value depends on whether the drawn documents contain such tokens (0.18 and 0.46).
We therefore also report the median over tokens, which changes by less than 0.002 between draws.
By either measure, every non-looped model keeps at least three times as much as Ouro after every group.
By the median, the share kept grows with every group, whereas Ouro keeps 5\% after every iteration.
In Ouro, where this perturbation is added after the RMSNorm, the RMSNorm term is $-0.002$, so normalization plays no part in the repair.

\begin{table}[ht]
\caption{\textbf{Random perturbations persist at least three times as strongly in all six non-looped text models as in Ouro.} After iteration or group 1, 2 or 3, we add a random vector with one quarter of the update's norm and measure persistence after the next iteration or group. We average each statistic over two samples of 200 documents.}
\label{tab:textctl}
\centering
\small
\setlength{\tabcolsep}{3pt}
\begin{tabular}{@{}lcccc@{}}
\toprule
Model & Layers & Group & Median over tokens & Pooled\\
\midrule
Ouro-1.4B (looped) & 24 & 24 & 0.05 / 0.05 / 0.05 & 0.05 / 0.05 / 0.06\\
SmolLM2-1.7B & 24 & 6 & 0.24 / 0.28 / 0.73 & 0.73 / 0.58 / 0.72\\
Qwen2.5-1.5B & 28 & 7 & 0.17 / 0.23 / 0.66 & 0.32 / 0.24 / 0.65\\
Qwen3-1.7B-Base & 28 & 7 & 0.40 / 0.73 / 0.93 & 0.41 / 0.74 / 0.93\\
OLMo-2-1B & 16 & 4 & 0.21 / 0.30 / 0.60 & 0.24 / 0.33 / 0.60\\
StableLM-2-1.6B & 24 & 6 & 0.24 / 0.45 / 0.82 & 0.26 / 0.47 / 0.95\\
Phi-1.5 & 24 & 6 & 0.41 / 0.54 / 0.88 & 0.91 / 0.63 / 0.88\\
\bottomrule
\end{tabular}
\end{table}

\section{Local Linear Analysis of One Iteration}
\label{app:jacobian}

Let $J$ be the Jacobian of one iteration or layer group at the clean state, including the final RMSNorm in Ouro. It maps input changes at all positions to output changes at all positions.
For a small perturbation $p$, persistence (\cref{eq:persist}) is, to first order, the Rayleigh quotient $p^\top H p / \lVert p \rVert^2$ of $H=(J+J^\top)/2$, since $p^\top J p=p^\top H p$.
Along an eigenvector of $H$, persistence equals its eigenvalue. Along a right singular vector of $J$, the norm ratio equals the corresponding singular value.

We compute products with $J$ and $J^\top$ by automatic differentiation at the input of iterations 2 to 4, for 32 held-out sequences per model.
The sequences are proteins of 100 to 300 residues, or text documents cut to 256 tokens starting from position 4.
From these products, we estimate the mean Rayleigh quotient of 16 random directions, the largest singular value by subspace iteration and the spectral radius with the Arnoldi method.
Stochastic Lanczos quadrature (60 steps, four probe vectors) gives the distributions of the symmetric-part eigenvalues and the squared singular values.
Finite differences match the products to within 0.2\%.

The Rayleigh quotient of random directions matches the measured persistence (\cref{tab:jacobian}).
For perturbations applied after recAMPLIFY iterations 1--3, the Rayleigh quotient for the next iteration ranges from 0.16 to 0.37. Measured persistence ranges from 0.16 to 0.40 for perturbations a quarter of the update's size.
In AMPLIFY it gives 0.84 to 0.97 against 0.86 to 0.97, and in Ouro 0.05 for both.
Both looped models are close to linear over the range we perturb.
In recAMPLIFY, a random perturbation as large as the update keeps 17--41\%, just like an infinitesimal one, and Ouro is linear up to a quarter of the update.
SmolLM2 is not: after its first group an infinitesimal perturbation keeps 26\% while one a quarter of the update keeps 73\%, with all tokens pooled (\cref{tab:textctl}).
The 1\% of tokens with the largest updates carry 57\% of the squared update norm and thus of the pooled measure, while the median token keeps 24\%, close to the infinitesimal value.

In Ouro, 90\% of the eigenvalues of $H$ fall below 0.5. The share is 64--84\% in recAMPLIFY, 29--39\% in AMPLIFY and 55--73\% in SmolLM2.
The largest singular values of $J$ reach 26--33 in recAMPLIFY and 66--249 in Ouro. In Ouro, a single token accounts for 80--85\% of the squared norm of the leading right singular vector.
Beyond the trained depth of recAMPLIFY, the fraction of eigenvalues of $H$ below 0.5 falls from 59\% after iteration 4 to 19\% after iteration 7. Over the same interval, random perturbations retain more of their original component (\cref{fig:extra}) even as the largest singular value falls from 27 to 8.

\clearpage
\begin{table}[!ht]
\caption{\textbf{Local response to a perturbation.} We report medians over 32 sequences for the Jacobian $J$ and its symmetric part $H$, and over eight sequences for finite perturbations. Ranges span iterations or groups 2 to 4. The first three rows compare the mean Rayleigh quotient of random directions with the measured persistence of random perturbations at two sizes. The next three rows give fractions of the spectrum.}
\label{tab:jacobian}
\centering
\small
\setlength{\tabcolsep}{2.5pt}
\begin{tabular}{@{}lcccc@{}}
\toprule
 & recAMPLIFY & AMPLIFY & Ouro & SmolLM2\\
\midrule
Random direction, Jacobian & 0.16--0.37 & 0.84--0.97 & 0.05 & 0.25--0.72\\
\quad finite, $\frac14$ update & 0.16--0.40 & 0.86--0.97 & 0.05 & 0.32--0.76\\
\quad finite, 1 update & 0.17--0.41 & 0.92--0.99 & 0.06--0.14 & 0.57--0.90\\
Eigenvalues of $H$ below 0.5 & 64--84\% & 29--39\% & 90\% & 55--73\%\\
Eigenvalues of $H$ above 1 & 1--9\% & 34--43\% & 3--7\% & 11--40\%\\
Singular values of $J$ above 1 & 5--19\% & 48--55\% & 5--8\% & 15--46\%\\
Largest singular value & 26--33 & 18--88 & 66--249 & 45--92\\
Spectral radius & 1.5--1.9 & 2.6--13 & 2.2--8.8 & 4.6--7.6\\
\bottomrule
\end{tabular}
\end{table}

\section{What Changes After a Feature Removal?}
\label{app:jointloss}

\paragraph{How much does the next ablation remove?}
We use the same 36 concepts and 45{,}912 token positions in Ouro and 66 concepts and 91{,}288 residue positions in recAMPLIFY as in \cref{tab:ablation}.
At each position and iteration, we save the vector that the eight selected features contribute to the clean update.
We then compare three ways of removing these features on every pass.
We can recompute the vector from the current update, keep its new direction and match its length to the saved length, or replay the saved vector itself. All three give the same single removals.
When matching lengths, we remove nothing if the saved vector is zero. If only the new vector is zero, we use the saved vector. With all sublayers free to respond, this last case accounts for 3.9\% of the total squared length removed at concept positions in Ouro and 0.014\% in recAMPLIFY.

\begin{table}[!ht]
\centering
\caption{\textbf{How the size and direction of each removal affect prediction loss.}
$S$ is the sum of the four single-pass loss increases. $J$ is the loss increase when we ablate all four passes. We pool loss over concept tokens in Ouro and average over concepts in recAMPLIFY, setting negative single increases to zero for proteins as in \cref{tab:ablation}. We hold the indicated sublayers at their clean outputs throughout each row. Brackets give 95\% intervals from 10{,}000 paired bootstrap samples of concepts.}
\label{tab:jointloss}
\small
\setlength{\tabcolsep}{3pt}
\begin{tabular}{@{}lrrrrrrr@{}}
\toprule
 & & \multicolumn{2}{c}{Recompute} & \multicolumn{2}{c}{Match length} & \multicolumn{2}{c}{Replay vector}\\
\cmidrule(lr){3-4}\cmidrule(lr){5-6}\cmidrule(l){7-8}
Held fixed & $S$ & $J$ & $J/S$ & $J$ & $J/S$ & $J$ & $J/S$\\
\midrule
\multicolumn{8}{@{}l}{\emph{Ouro-1.4B}}\\
None & 0.443 & 1.510 & 3.41 [2.72, 4.10] & 0.578 & 1.30 [0.97, 1.67] & 0.431 & 0.97 [0.87, 1.06]\\
MLPs, 2 & 0.375 & 1.098 & 2.93 [2.51, 3.29] & 0.596 & 1.59 [0.99, 2.17] & 0.397 & 1.06 [0.98, 1.12]\\
MLPs, 2--4 & 14.599 & 8.102 & 0.55 [0.50, 0.66] & 8.096 & 0.55 [0.50, 0.65] & 8.005 & 0.55 [0.49, 0.64]\\
Attention, 2--4 & 0.729 & 1.623 & 2.23 [1.45, 3.04] & 0.750 & 1.03 [0.62, 1.56] & 0.534 & 0.73 [0.52, 0.95]\\
\midrule
\multicolumn{8}{@{}l}{\emph{recAMPLIFY-1m}}\\
None & 0.0251 & 0.1041 & 4.15 [3.30, 5.11] & 0.0507 & 2.02 [1.68, 2.48] & 0.0522 & 2.08 [1.73, 2.55]\\
\bottomrule
\end{tabular}
\end{table}

Matching lengths reduces the excess loss $J-S$ by 87\% in Ouro and 68\% in recAMPLIFY. When we replay the full vectors, the four single increases nearly add up in Ouro. In recAMPLIFY the joint increase is still twice their sum.

\paragraph{How does holding the MLPs fixed affect loss in Ouro?}
Without an ablation, all three controls reproduce the clean loss exactly.
Holding just the second iteration's MLPs fixed reduces the excess loss $J-S$ by 0.34 [0.20, 0.46].
When we match lengths, the same intervention changes $J-S$ by $+0.086$ [$-0.010$, 0.232].
Holding the MLPs fixed throughout iterations 2--4 makes even a single removal costly.
The four single loss increases then sum to 14.599, well above the joint increase of 8.102.
The joint increase also reaches 4.48 at other tokens, so this intervention affects predictions well beyond the concept positions.

\clearpage
\paragraph{What if we use a shared SAE for every model?}
We reselect the eight features per concept and layer group with one shared dictionary per non-looped model, keeping the same test examples. The ratio $J/S$ changes from 1.05 to 1.06 [0.98, 1.17] in SmolLM2 and from 1.15 to 1.16 [1.03, 1.31] in AMPLIFY, compared with 3.41 in Ouro and 4.15 in recAMPLIFY.

\paragraph{Where does the state move?}
A model can restore the component we removed while changing the state in other directions.
In Ouro, after a removal at iteration 1, the next state differs from the clean state by more than the size of the removal for 33 of 36 concepts.
For 27 of these, $|\pi_1|<0.5$.
After removals at iterations 2 and 3, the next state moves closer to the clean state for 35 and 36 concepts, respectively.
These are also the iterations where the removed features themselves carry most of the repair (\cref{tab:writeback}).

\begin{table}[ht]
\centering
\caption{\textbf{How much of a concept removal survives one more iteration?}
Persistence $\pi_k$ measures the signed component along the removal (\cref{eq:persist}). The norm ratio $R_k=\lVert\Delta z_{k+1}\rVert/\lVert p\rVert$ measures the change in all directions, using the state after normalization in Ouro.
We report medians over concepts for both measures, with $k$ the iteration or layer group where we remove the features.}
\label{tab:fullnorm}
\small
\begin{tabular}{@{}lrrrrrr@{}}
\toprule
 & \multicolumn{3}{c}{Persistence $\pi_k$} & \multicolumn{3}{c}{Norm ratio $R_k$}\\
\cmidrule(lr){2-4}\cmidrule(l){5-7}
Model & $k=1$ & $k=2$ & $k=3$ & $k=1$ & $k=2$ & $k=3$\\
\midrule
Ouro-1.4B & 0.19 & $-0.03$ & $-0.03$ & 1.70 & 0.54 & 0.44\\
SmolLM2-1.7B & 0.67 & 0.58 & 0.85 & 1.63 & 1.64 & 4.28\\
recAMPLIFY-1m & 0.20 & 0.44 & 0.60 & 0.95 & 1.01 & 1.18\\
AMPLIFY-350M & 0.97 & 0.96 & 0.72 & 2.05 & 1.40 & 1.57\\
\bottomrule
\end{tabular}
\end{table}

\paragraph{Can we still read out the concept?}
We train a separate logistic regression for each model, concept and iteration or layer group. Each probe reads the outgoing hidden state, after RMSNorm in Ouro.
On the selection half, we use 200 documents per text domain or up to 60 proteins with the annotation and 60 without it per concept. We standardize each coordinate, fit the probe with an $\ell_2$ penalty of $10^{-4}$ and choose the threshold that maximizes F1 on these clean examples.
We then fix the weights and threshold and score the same held-out positions with and without a removal at iteration 1. We use the 40 test documents or up to 30 test proteins per concept from \cref{tab:ablation}. For readout, the protein sequences are unmasked.

\begin{table}[!ht]
\centering
\caption{\textbf{The gap in concept readout narrows on the next pass.}
For each concept and iteration or layer group, we fit a probe on clean states and apply it to both runs. We subtract F1 after a first-pass removal from clean F1 and average the gap over concepts. The last column gives the decrease from the first to the second pass with a 95\% interval from 10{,}000 paired bootstrap samples of concepts.}
\label{tab:readout}
\small
\begin{tabular}{@{}lrrrrr@{}}
\toprule
& \multicolumn{4}{c}{Mean F1 gap} & \\
\cmidrule(lr){2-5}
Model & 1 & 2 & 3 & 4 & Decrease from 1 to 2\\
\midrule
Ouro-1.4B & 0.370 & 0.091 & 0.054 & 0.044 & 0.279 [0.224, 0.337]\\
SmolLM2-1.7B & 0.202 & 0.138 & 0.098 & 0.073 & 0.064 [0.041, 0.088]\\
recAMPLIFY-1m & 0.406 & 0.057 & 0.012 & 0.006 & 0.349 [0.275, 0.424]\\
AMPLIFY-350M & 0.338 & 0.177 & 0.157 & 0.138 & 0.162 [0.103, 0.224]\\
\bottomrule
\end{tabular}
\end{table}

In Ouro, mean F1 in the ablated run rises from 0.377 to 0.645, while clean F1 changes from 0.747 to 0.736. In recAMPLIFY, the corresponding changes are 0.309 to 0.662 and 0.715 to 0.719.
Replacing the first removal with a random direction of the same length gives an initial mean F1 gap of 0.009 in Ouro and 0.006 in recAMPLIFY.

\section*{Icon credits for Figure~\ref*{fig:teaser}a}
\noindent Book icon designed by \href{https://www.flaticon.com/authors/nuricon}{Nuricon} from \href{https://www.flaticon.com/free-icon/open-book_10799071}{Flaticon}.\\
Protein icon designed by \href{https://www.flaticon.com/authors/panjiulumid}{panjiulum.id} from \href{https://www.flaticon.com/free-icon/protein_15052491}{Flaticon}.

\end{document}